\documentclass{article} 
\usepackage[preprint]{tmlr}

\usepackage{amsmath,amsfonts,bm}

\def\eqref#1{equation~\ref{#1}}

\def\1{\bm{1}}

\DeclareMathAlphabet{\mathsfit}{\encodingdefault}{\sfdefault}{m}{sl}
\SetMathAlphabet{\mathsfit}{bold}{\encodingdefault}{\sfdefault}{bx}{n}

\usepackage{amsmath}
\usepackage{amssymb}
\usepackage{amsthm}
\usepackage{booktabs}
\usepackage{graphicx}
\usepackage{enumitem}
\usepackage{algorithm}
\usepackage{algorithmic}
\usepackage{microtype}
\usepackage{hyperref}
\usepackage{url}
\usepackage{xcolor}
\usepackage{placeins}

\newif\ifrebuttal
\rebuttalfalse
\definecolor{revblue}{RGB}{0,62,190}
\newcommand{\rev}[1]{\ifrebuttal{\color{revblue}#1}\else#1\fi}
\newcommand{\revcolor}{\ifrebuttal\color{revblue}\fi}

\newcommand{\rebuttaltable}[3]{%
  \IfFileExists{rebuttal_tables/#1}{%
    \begin{table}[!htbp]\revcolor
    \caption{#2}\label{#3}\centering\small
    \input{rebuttal_tables/#1}
    \end{table}}{}}
\newcommand{\rebuttalcite}[2]{\IfFileExists{rebuttal_tables/#1}{#2}{}}

\graphicspath{{imgs/}{../paper_assets/figures/}}

\newtheorem{proposition}{Proposition}
\newcommand{\EH}{E_{\mathrm{H}}}
\newcommand{\EV}{E_{\mathrm{V}}}
\newcommand{\Rfull}{R^2_{\mathrm{full}}}

\title{Temporal Causal Observability: Separating Persistent Causal State from Perceptual Access}

\author{\name Shang Gao, Franz G\"{o}tz-Hahn, and Bernhard Sick \\
        \addr University of Kassel, Germany}

\begin{document}

\maketitle
\let\AND\relax 

\begin{abstract}
Temporal causal representation learning can recover latent causal factors and
their dynamics, yet still fail when perceptual access changes over time: a
change in observation need not imply a change in the underlying causal state.
We formalize this distinction as Temporal Causal Observability (TCO),
separating causal-state evolution from time-varying factor-wise perceptual
access, and study controlled interventions that alter access while preserving
the causal trajectory. We establish an identifiability boundary: when
inaccessible factors are replaced by samples from their conditional
distributions, access cannot be identified from a single frame. Under
conditional orthogonality, synchronized reference evidence can evaluate the
expected benefit of a fixed correction without observing the true state, but
does not determine when that correction should be applied. This motivates
Regime-Marginalized Elimination (RME), which maintains causal states inferred
by frozen temporal CRL models by marginalizing over latent access regimes
rather than making hard validity decisions. On four backbones (CITRIS, BISCUIT,
CaRiNG, and DMS), changing access lowers factor recovery to about the level
expected from an encoder that faithfully reports the replaced content. In
recursive updates on eight frozen CITRIS representations, RME lowers the error
on frames with a hidden view by 22--74\% compared with the median of views, by
7--34\% compared with hard validity decisions, and by 17--78\% compared with
robust filters. On CITRIS--Voronoi, the recursive advantage over hard validity
decisions remains without known block boundaries and with replacements that
bring tested single-frame detectors close to chance. In one-step updates on
five BISCUIT systems, RME also beats the hard-validity rule on every system.
RME remains limited when multiple views share misleading evidence or no valid
view remains. These results establish TCO as a distinct post-identification
problem: learning causal factors and their dynamics does not determine when new
perceptual evidence should update their maintained states.
\end{abstract}

\section{Introduction}
\label{sec:introduction}

\begin{figure}[t]
\centering
\includegraphics[width=\linewidth]{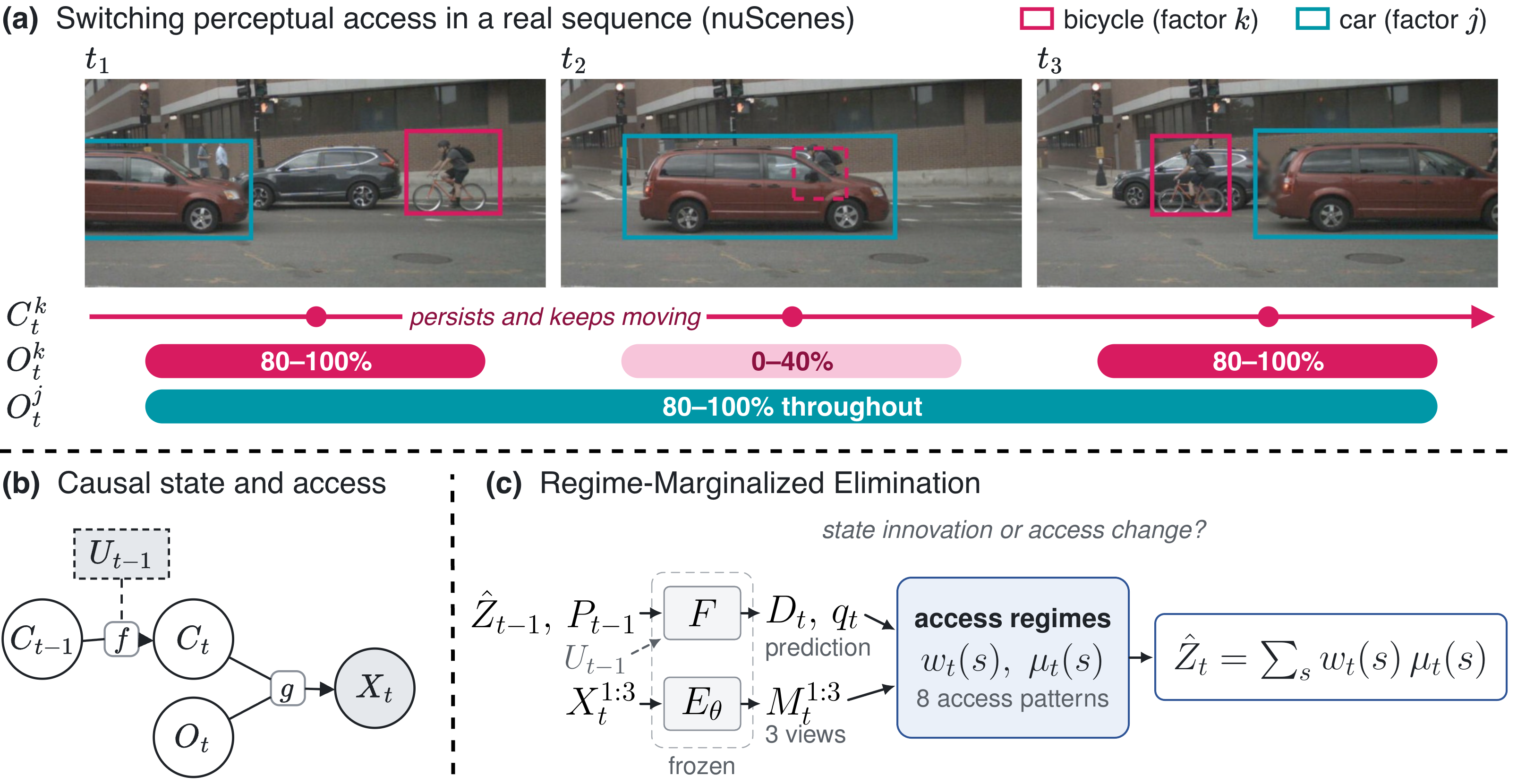}
\caption{\textbf{The state persists while access changes.}
(a) In a nuScenes sequence, a bicycle passes behind a car and reappears
\citep{caesar2020nuscenes}; percentages are the dataset's visibility bins.
The bicycle's causal state $C_t^k$ keeps evolving while its perceptual access
$O_t^k$ drops. (b) State and access enter the observation through separate
mechanisms. (c) RME passes the previous estimate and its variance through the
frozen transition $F$ to get the prediction $(D_t,q_t)$. Using three
synchronized encodings $M_t^{1:3}$, it gives each of the $2^3$ access patterns
$s$ of the current block a weight $w_t(s)$ and averages the pattern-specific
updates $\mu_t(s)$.}
\label{fig:framework}
\end{figure}

Temporal CRL recovers causal variables from high-dimensional observations and
learns how they evolve \citep{lippe2022citris,lippe2023biscuit,yao2022tdrl}.
Consider a cyclist who passes behind a car and reappears
(Figure~\ref{fig:framework}a). A temporal CRL model may represent the
cyclist's position and dynamics well. The cyclist keeps moving the whole time.
What changes is the camera's view of the cyclist. Identifying the causal
factors leaves open a question that comes up at every frame: \emph{given a
learned causal state and its dynamics, when should a new encoding change the
current state estimate?}

The learned dynamics predict the state, $D_t$, and the encoder reads the
current frame, $M_t$. When the two disagree, there are two possible reasons.
The state may have really changed, for example because the cyclist braked. Or
the camera may have lost sight of the cyclist, so the encoder reads whatever
now covers it. A faithful encoder reports what is in the image in both cases.
Identifying the causal factors therefore does not tell us how to keep the
state estimate correct.

We call this problem \textbf{Temporal Causal Observability (TCO)}. It starts
after the causal factors have been identified. TCO separates the persistent
causal state $C_t$ from the factor-wise perceptual access $O_t$, that is, from
whether the current observation still shows each factor. We study TCO by
intervening on access instead of on the world. For one factor at a time, we
replace the image content that shows the factor with a plausible alternative,
while the causal trajectory and all transition inputs stay fixed. Each factor
is seen in three synchronized views, and access fails independently in each
view. A hidden factor is usually still visible in some view. The task is to maintain the state from a mix of valid and replaced evidence.

The paper follows one chain of questions, and each answer leads to the next.
\begin{enumerate}[leftmargin=*,itemsep=1pt,topsep=2pt]
\item \emph{Is the representation at fault?} No. Encoders pass the replaced
content through, close to what a one-line calculation predicts
(Section~\ref{sec:single_frame}, Table~\ref{tab:access}). If the replacement
follows the factor's conditional distribution, no per-frame model can detect
it (Proposition~\ref{prop:frame}).
\item \emph{Can synchronized evidence decide the update?} Not on its own. A
synchronized reference measures the average benefit of a fixed correction when
its error is, on average, orthogonal to the correction
(Proposition~\ref{prop:reference}). A replaced reference breaks this
condition, so which views are valid must itself be inferred.
\item \emph{How can the causal state be maintained?} RME averages the state
update over the possible access patterns (Section~\ref{sec:rme}). With a scale
calibrated to the representation and with propagated uncertainty, it maintains
the state over time and makes smaller errors on frames with a hidden view than
rules that commit to a single pattern
(Sections~\ref{sec:exp_recursive}--\ref{sec:exp_why}).
\end{enumerate}

On eight frozen CITRIS representations, recursive RME makes smaller errors on
frames where some view is hidden (the hidden error) than each of the following:
the median of views, hard decisions about which views are valid, and recursive
$\chi^2$-gated and Student-$t$ filters. This holds in every representation
(Table~\ref{tab:recursive}; Appendix~\ref{app:reb_filters}). The advantage over
hard decisions remains without known block boundaries, with correlated view
errors, and with approximately conditional donors (Table~\ref{tab:robustness};
Appendix~\ref{app:rebuttal}). It also holds in one-step updates on BISCUIT
(Table~\ref{tab:controls}). Sharing one access pattern across the coordinates
of each learned causal factor helps (Section~\ref{sec:exp_why}). RME fails when
views lose access together and show the same replacement, and when no view is
valid (Section~\ref{sec:discussion}). Together, these results make TCO a
testable problem, and the errors it describes do not come from poor factor
recovery.

Our contributions are:
\begin{enumerate}[label=(\roman*),leftmargin=*,itemsep=1pt,topsep=2pt]
\item TCO, a framework that intervenes on perceptual access after learning. It
separates the persistent causal state from access to that state and comes with
a closed-form manipulation check (Section~\ref{sec:tco},
Eq.~\ref{eq:manipulation}, Table~\ref{tab:access}A).
\item An information boundary for updating a learned causal state. Under
distribution-matched replacement, access cannot be identified from a single
frame (Proposition~\ref{prop:frame}). A synchronized reference identifies the
benefit of a fixed correction under a conditional orthogonality condition,
which replaced references violate (Proposition~\ref{prop:reference},
Figure~\ref{fig:reference_recursive}a).
\item RME, a minimal update rule that maintains the state of a frozen causal
representation when evidence about access validity is available
(Section~\ref{sec:rme}; Tables~\ref{tab:recursive} and~\ref{tab:controls}).
Matched ablations show the roles of the representation-specific scale, the
propagated state uncertainty, and the alignment between access regimes and the
learned causal factors (Section~\ref{sec:exp_why}, Table~\ref{tab:anchored}).
Further tests relax the protocol (Table~\ref{tab:robustness}) and show where
RME fails (Section~\ref{sec:discussion}, Appendix~\ref{app:rebuttal}).
\end{enumerate}

\section{Related Work}
\label{sec:related_work}

\paragraph{Temporal causal representation learning.}
CRL recovers latent variables that match the causal structure of a system
\citep{scholkopf2021causal}. In time series, identifiability comes from
observed intervention targets \citep{lippe2022citris,lippe2023icitris},
binary interactions \citep{lippe2023biscuit}, temporal structure and
nonstationarity \citep{yao2022tdrl,song2023nctrl}, or sparse
mechanisms \citep{lachapelle2022mechanism}. These methods study which latent
variables and mechanisms can be identified. TCO starts after this step. Given
the learned factors and dynamics, it asks when new evidence should change the
state.

\paragraph{Partial observability.}
Multi-view CRL identifies what is shared across partial views
\citep{yao2024multiview}, sparsity principles handle instance-dependent
partial observability \citep{xu2024sparsity}, and CaRiNG recovers latent
processes under non-invertible generation from temporal context
\citep{chen2024caring}. These works recover information from incomplete
observations during learning. TCO keeps the trajectory fixed and changes
access after learning, including replacements that look like valid evidence.

\paragraph{State estimation with unreliable measurements.}
Filtering separates dynamics from measurement noise
\citep{sarkka2013filtering}. Robust filters down-weight measurements that
deviate strongly from the prediction
\citep{agamennoni2012heavy,fang2018saturation}, probabilistic data
association averages over which measurement comes from the target
\citep{barshalom1975pda}, and interacting multiple models average over
switching regimes \citep{blom1988imm}. Learned state-space models filter in
learned feature spaces \citep{fraccaro2017kvae,becker2019rkn}, and trackers
learn object permanence through occlusion \citep{tokmakov2021permanence}.
RME uses the standard idea of averaging over regimes, and we do not claim it
as a new filtering method. Our contribution is the TCO problem in temporal
CRL, its information boundary, and tests of what it takes to maintain a frozen
learned causal state when access changes. Our reference score is related to
learning from noisy targets \citep{lehtinen2018noise2noise,batson2019noise2self}.

\section{Temporal Causal Observability}
\label{sec:tco}

Temporal causal representation learning aims to recover causal factors that
persist and evolve over time. Whether a factor exists and evolves is a
different question from whether the current observation gives reliable
evidence about it. We call this distinction \textbf{Temporal Causal
Observability (TCO)}.

\paragraph{Causal state and perceptual access.}
Let
\(
C_t=(C_t^1,\ldots,C_t^K)
\)
denote the causal state at time \(t\). Each factor evolves according to
\begin{equation}
C_t^k
=
f_k\!\left(
C_{t-1}^{\mathrm{Pa}(k)}, U_{t-1}, \epsilon_t^k
\right),
\label{eq:causal_dynamics}
\end{equation}
where \(U_{t-1}\) is an optional observed input, omitted for autonomous
dynamics. We add factor-wise perceptual access
\(
O_t=(O_t^1,\ldots,O_t^K)
\)
through the observation mechanism
\begin{equation}
X_t = g(C_t,O_t,\eta_t).
\label{eq:observation}
\end{equation}
The two equations play different roles. Eq.~\ref{eq:causal_dynamics}
describes how the state evolves, and Eq.~\ref{eq:observation} describes how
the state appears in the observation. A factor can therefore persist and
evolve while its current access changes. An intervention
\(\mathrm{do}(O_t^k=0)\) changes only the observation mechanism. It leaves the
structural equation for \(C_t^k\), the causal trajectory, and the transition
inputs unchanged.

\paragraph{Prediction and current encoding.}
We consider a pretrained and frozen temporal CRL model with encoder \(E_\theta\)
and learned transition \(F\). The dynamics predict the current state from the
previous estimate, and the encoder reads the current observation:
\begin{equation}
D_t = F(\hat Z_{t-1},U_{t-1}),
\qquad
M_t = E_\theta(X_t).
\label{eq:prediction_measurement}
\end{equation}
Here \(D_t\) is the prediction from the learned causal dynamics and \(M_t\)
is the current encoding. A disagreement \(D_t\neq M_t\) has two possible
causes: a real change of the causal state, or a change in perceptual access.
In both cases the encoding correctly reflects the observation.

\subsection{What the current observation can reveal}
\label{sec:single_frame}

When a factor is made inaccessible, we replace the image content that carries
it with a plausible value taken from another sample. We call this sample the
donor. The new observation is rendered through the same mechanism. For a
standardized
factor and a least-squares probe with full-access fit
\(R^2_{\mathrm{full}}\), if a fraction \(p\) of observations keeps access and
the replacement is independent of the target, then
\begin{equation}
R^2_{\mathrm{changed}}
=
(2p-1)R^2_{\mathrm{full}}.
\label{eq:manipulation}
\end{equation}
Appendix~\ref{app:manipulation} gives the derivation. We use this relation as
a manipulation check. If the observed drop follows Eq.~\ref{eq:manipulation},
the encoder passes the replaced evidence through as it should, and the drop is
not a failure to represent the factor.

\begin{proposition}[Single-frame non-identifiability]
\label{prop:frame}
Suppose the replacement satisfies
\[
\tilde C_t^k \sim P(C_t^k \mid C_t^{-k}),
\qquad
\tilde C_t^k \perp C_t^k \mid C_t^{-k},
\]
and is rendered through the same observation mechanism with the same
exogenous-noise law. Then \(X_t\) has the same distribution under
\(O_t^k=1\) and \(O_t^k=0\). Consequently, any detector of \(O_t^k\)
that observes only \(X_t\) has ROC AUC \(1/2\), and
\begin{equation}
p(O_t^k=1\mid X_t)=p(O_t^k=1).
\end{equation}
\end{proposition}

Appendix~\ref{app:frame} gives the proof. Under this construction, a better
encoder for the current frame cannot recover access validity, and additional
evidence must come from outside the current observation. Our donors are drawn
from an empirical pool and only approximate the condition of
Proposition~\ref{prop:frame}. Appendix~\ref{app:reb_donor} measures how
detectable they are from a single frame and repeats the main test with
approximately conditional donors.

\subsection{What a synchronized reference can reveal}
\label{sec:reference}

Consider a correction rule fixed in advance, $U_t=u(D_t,M_t)$, and let
$Z_t^\star$ be the persistent causal state expressed in the learned
coordinates. The benefit of correcting is
\begin{equation}
  \Delta_t=\|D_t-Z_t^\star\|_Q^2-\|U_t-Z_t^\star\|_Q^2,
  \qquad \|a\|_Q^2=a^\top Qa .
  \label{eq:correction_benefit}
\end{equation}
We cannot compute $\Delta_t$, because the target is not observed. A
synchronized reference $W_t=Z_t^\star+\xi_t$, such as another view of the same
moment, gives the score
$\Gamma_t=\|D_t-W_t\|_Q^2-\|U_t-W_t\|_Q^2$. Expanding both squares gives
\begin{equation}
  \Gamma_t-\Delta_t=2\langle U_t-D_t,\xi_t\rangle_Q .
  \label{eq:reference_identity}
\end{equation}
\begin{proposition}[Reference identification]\label{prop:reference}
Let the correction rule be fixed before scoring. If
$\mathbb{E}[\langle U_t-D_t,\xi_t\rangle_Q\mid\mathcal{H}_t]=0$ for
conditioning information $\mathcal{H}_t$, then
$\mathbb{E}[\Gamma_t\mid\mathcal{H}_t]=\mathbb{E}[\Delta_t\mid\mathcal{H}_t]$.
\end{proposition}

The reference does not need to be free of noise. It is enough that its error
is orthogonal to the correction direction in expectation. A replaced reference
usually breaks this condition, because its error is no longer centered on the
maintained causal state. The learned dynamics cannot act as the reference
either, since setting \(W_t=D_t\) makes every non-trivial correction look
harmful.

Propositions~\ref{prop:frame} and~\ref{prop:reference} mark the information
boundary of TCO. The current frame may not show whether its evidence still
refers to the maintained factor. Synchronized evidence can evaluate a fixed
correction when the reference is suitable. Even then, knowing the average
benefit of a correction does not, in general, tell us which correction to
apply to an individual sample. Access validity stays hidden and has to be
inferred together with the causal state.

\section{Maintaining Learned Causal State with RME}
\label{sec:rme}

Section~\ref{sec:tco} showed what the available evidence can and cannot
identify. RME handles the remaining update problem by treating perceptual
access as a hidden regime. It does not pick one access hypothesis and commit
to its state update. It keeps the competing hypotheses and averages their
state estimates.

\paragraph{Latent access regimes.}
Assume \(V\) synchronized encodings
\(
M_t^1,\ldots,M_t^V
\)
of the same factor. An access pattern
\begin{equation}
s=(s_1,\ldots,s_V)\in\{0,1\}^V
\end{equation}
states which encodings currently show that factor. We call each pattern an
access regime. We assume that access stays the same within a block of \(L\)
frames with known boundaries (Appendix~\ref{app:reb_boundaries} drops this
assumption), and we use the prior
\begin{equation}
\pi(s)
=
\prod_{v=1}^{V}
p^{s_v}(1-p)^{1-s_v},
\label{eq:regime_prior}
\end{equation}
where \(p\) is the assumed access probability. With the three synchronized
encodings of our main setting, there are \(2^3=8\) regimes.

For each learned coordinate, we use a simple channel model. The dynamics
prediction defines
\begin{equation}
Z_t\mid D_t
\sim
\mathcal N(D_t,q_t),
\label{eq:state_channel}
\end{equation}
and an encoding is modeled as
\begin{equation}
M_t^v\mid Z_t,s_v
\sim
\begin{cases}
\mathcal N(Z_t,r), & s_v=1,\\[2mm]
\mathcal N(m_0,\sigma_0^2+r), & s_v=0,
\end{cases}
\label{eq:measurement_channel}
\end{equation}
where \(m_0\) and \(\sigma_0^2\) are the mean and variance of the learned
coordinate on training data. TCO defines perceptual access per causal factor.
The coordinates that the frozen CRL model assigns to the same factor
\(C_t^k\) share its access variable \(O_t^k\) and one access regime.
In this way the update follows the factors of the learned causal
representation, and the coordinates of one factor do not get separate access
patterns.

\paragraph{Regime-marginalized update.}
Let \(\mathcal I_t\) be the frames of the current block observed so far.
Integrating out the latent state in
Eqs.~\ref{eq:state_channel}--\ref{eq:measurement_channel}
gives a likelihood \(\ell_u(s)\) for each regime, and the posterior weight of
the regime is
\begin{equation}
w_t(s)
\propto
\pi(s)
\prod_{u\in\mathcal I_t}\ell_u(s).
\label{eq:regime_weight}
\end{equation}
For a given pattern \(s\), the state estimate combines the dynamics prediction
with the encodings that are valid under that pattern:
\begin{equation}
\mu_t(s)
=
\frac{
D_t/q_t
+
\sum_{v:s_v=1} M_t^v/r
}{
1/q_t + |s|/r
},
\qquad
|s|=\sum_v s_v .
\label{eq:regime_update}
\end{equation}
If no encoding is valid, the estimate stays at \(D_t\). RME then averages over
the regimes,
\begin{equation}
\boxed{
\hat Z_t
=
\sum_s w_t(s)\mu_t(s)
}
\label{eq:rme}
\end{equation}
instead of committing to the most probable pattern. The same weights give the
posterior variance of the maintained state through the law of total variance
(Appendix~\ref{app:rme}).

\paragraph{Relation to the reference analysis.}
Proposition~\ref{prop:reference} says when a synchronized reference can
evaluate the expected benefit \(\Delta_t\) of a correction fixed before
scoring. It does not determine the access regimes that an adaptive update
needs. RME instead puts a measurement model on these regimes and averages the
corresponding state estimates. The two are linked through the objective. Since
\(\|D_t-Z_t^\star\|_Q^2\) does not depend on the correction, minimizing the
expected squared error given the evidence is the same as maximizing the
expected benefit \(\mathbb{E}[\Delta_t\mid\text{evidence}]\). Under the model,
the posterior mean does this for a given prediction (Appendix~\ref{app:rme}).
The recursive version remains an approximate inference procedure. Two other
results shape the rule. Under matched replacement,
Proposition~\ref{prop:frame} rules out detecting validity from a single frame,
so RME uses synchronized views and the recent past. When reference scores are
used to choose a correction for each sample, they are in general no longer
unbiased (Appendix~\ref{app:gate}). RME therefore weights regimes by their
likelihood and does not threshold \(\Gamma_t\). The reference analysis sets the
information boundary, and RME is one update rule that works within it under
additional assumptions about the observations.

\paragraph{Learned coordinates and recursive maintenance.}
Two more quantities matter when Eq.~\ref{eq:rme} is applied to a frozen causal
representation. First, learned coordinates have no natural physical scale. We
therefore estimate the measurement variance \(r\) from the frozen encoder on
training data, and the transition residual variance from held-out training
trajectories. No test state and no access label is used in this calibration.
Second, under recursive maintenance the previous estimate \(\hat Z_{t-1}\) is
itself uncertain. We propagate its variance through the frozen transition to
get the predictive uncertainty \(q_t\), so the previous estimate is not treated
as exact.

We use two protocols. In a one-step update, the dynamics prediction starts from
the clean encoding of the previous frame, so a single update can be studied on
its own. In recursive maintenance, the model receives one clean encoding at
\(t=0\) and afterwards feeds back its own state estimate. Both protocols use
only observations up to the current time. Appendix~\ref{app:rme} gives the
calibration, the uncertainty propagation, the integrated likelihood, and the
full recursive algorithm.

\section{Experiments}
\label{sec:experiments}

\paragraph{Setup.}
We freeze temporal CRL backbones trained on full observations. CITRIS is
trained on interventional Pong (three representation seeds) and on Voronoi
(five seeds), and BISCUIT on robotic-arm Voronoi (five independently generated
and trained systems). We use CaRiNG and a mechanism-sparsity backbone (DMS) to
test the limits of the approach. Each test sequence is rendered as three
synchronized views of one scene, each with its own replacement mask. For every
factor and view, access is withheld on 20\% of four-frame blocks ($p=0.8$),
with masks drawn separately for each view. Withheld content is replaced in one
of two ways. IND draws a new donor value independently at each frame. COH
copies a temporally coherent segment from another trajectory.

We report two errors. Both are averaged over factors and measured in
standardized factor units through probes fitted on training data. The hidden
error $\EH$ is computed on frames where at least one view misses the factor,
and the all-valid error $\EV$ on frames where all three views show it. We also
report aggregate $R^2$. Among the frames counted in $\EH$, 78--79\% keep two
valid views, 19--20\% keep one, and 1.5--1.7\% keep none, so $\EH$ mainly
measures maintenance from a mix of valid and replaced evidence. The unit of
replication is a representation or system, and intervals are paired bootstraps
over these units. Within each seed, all compared methods share the same frozen
encodings, transitions, masks, and donors (Appendix~\ref{app:reproducibility}).
Appendix~\ref{app:rebuttal} relaxes the assumptions of this protocol, and
Table~\ref{tab:robustness} summarizes the results.

\subsection{Changing perceptual access breaks causal-state recovery}
\label{sec:exp_access}

\begin{table}[t]
\caption{\textbf{Changing access breaks recovery, and the current observation
alone is not enough.}
$p=0.8$. (A) Probe $R^2$ under full and changed access with IND or COH
replacement, and the prediction of Eq.~\ref{eq:manipulation}. CaRiNG is
scored on frames whose target is hidden (effective $p=0$). (B) Aggregate $R^2$
on CITRIS--Voronoi when a model receives more information. The GRU is trained
on state labels. It measures the value of extra information and is not a
matched baseline for RME.}
\label{tab:access}
\centering
\small
\begin{minipage}[t]{0.585\linewidth}
\centering
\setlength{\tabcolsep}{3.5pt}
\begin{tabular}{@{}lcccc@{}}
\multicolumn{5}{@{}l}{\textbf{A.} Faithful encoders pass donors through}\\
\toprule
System & Full & IND & COH & $(2p{-}1)\Rfull$\\
\midrule
CITRIS--Voronoi & .985 & .557 & .595 & .591\\
BISCUIT--Arm-Voronoi & .985 & .534 & .593 & .591\\
CaRiNG--NG & .802 & $-.802$ & $-.805$ & $-.802$\\
DMS, native & .599 & .363 & -- & .359\\
\bottomrule
\end{tabular}
\end{minipage}\hfill
\begin{minipage}[t]{0.395\linewidth}
\centering
\setlength{\tabcolsep}{3.5pt}
\begin{tabular}{@{}lcc@{}}
\multicolumn{3}{@{}l}{\textbf{B.} What additional information helps?}\\
\toprule
Model & IND & COH\\
\midrule
Frozen encoder & .557 & .595\\
Access-matched retraining & .548 & .585\\
Supervised GRU, one view & .691 & .679\\
\bottomrule
\end{tabular}
\end{minipage}
\end{table}

Table~\ref{tab:access}A shows the same pattern on four backbones. Under
changed access, recovery falls to about the value that
Eq.~\ref{eq:manipulation} predicts: $0.6\times0.985=0.591$ on both Voronoi
systems, where recovery under full access is nearly perfect, $0.359$ on DMS,
and $-0.802$ on CaRiNG frames whose target is hidden. The encoders do what
they should and report the donor. Table~\ref{tab:access}B asks what extra
information helps. Retraining the encoder on partially observed data leaves
recovery at 0.548. This is below the 0.591 of Eq.~\ref{eq:manipulation}, and
far below the \(p\,\Rfull\approx0.79\) or more that a per-frame model could
reach if it detected every replacement. Retraining stays this low even though
these donors are weakly detectable from one frame (AUROC up to 0.62;
Appendix~\ref{app:reb_donor}). A
supervised GRU that sees the history of one view reaches 0.691, so temporal
history recovers part of the lost information. The GRU is trained on state
labels. We use it only to measure the value of this information, not as a
baseline for RME.

\begin{figure}[b]
\centering
\includegraphics[width=\linewidth]{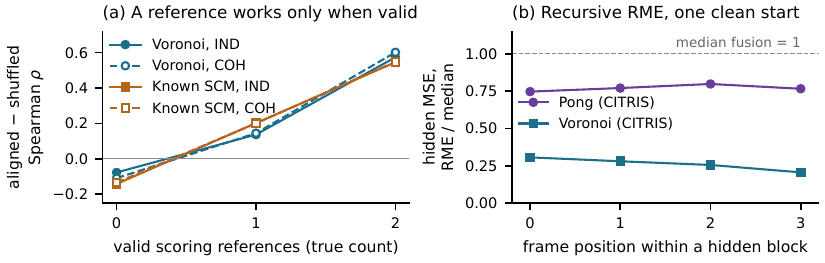}
\caption{\textbf{Valid references help, and recursive RME keeps its advantage
across a hidden block.} (a) Spearman correlation between the synchronized
score and the realized correction benefit, minus that of a shuffled reference,
grouped by how many of the two scoring references are valid. (b) Recursive RME
with calibrated scale and propagated uncertainty. Hidden error relative to the
median of views (median fusion) at each frame of a hidden block, IND
replacement.}
\label{fig:reference_recursive}
\end{figure}

We also test the value of synchronized evidence directly. We score the fixed
correction $U_t=M_t^v$ with a reference that averages the two other views.
We then compare how well the score ranks the realized benefit $\Delta_t$ with
the ranking obtained from a shuffled reference. With two valid references, the
Spearman correlation improves by 0.55--0.60
(Figure~\ref{fig:reference_recursive}a). With one valid reference the
improvement shrinks to 0.14--0.20, and with none it becomes negative. Spearman
correlation measures ranking, not unbiasedness. Still, this is the pattern we
expect when replaced references break the condition of
Proposition~\ref{prop:reference}. Synchronized evidence helps where it is
valid, so its validity must be inferred together with the state.

\subsection{RME maintains state under ambiguous evidence}
\label{sec:exp_recursive}

\begin{table}[t]
\caption{\textbf{Recursive causal-state maintenance: same evidence, different
decisions.} Every method starts from one clean encoding at $t=0$ and then feeds
back its own mean and variance through the frozen transition. All methods
share the calibrated scale, the evidence of the current block so far, and the
same Monte Carlo draws. $p=0.8$; means over three Pong and five Voronoi
representations; lower is better. Block MAP commits to the most probable
access regime, hard validity keeps the views whose posterior validity is at
least 0.5, and RME averages over access regimes.}
\label{tab:recursive}
\centering
\small
\setlength{\tabcolsep}{3.8pt}
\begin{tabular}{@{}lcccccccc@{}}
\toprule
& \multicolumn{2}{c}{Pong, IND} & \multicolumn{2}{c}{Pong, COH} & \multicolumn{2}{c}{Voronoi, IND} & \multicolumn{2}{c}{Voronoi, COH}\\
\cmidrule(lr){2-3}\cmidrule(lr){4-5}\cmidrule(lr){6-7}\cmidrule(lr){8-9}
Recursive update & $\EH$ & $\EV$ & $\EH$ & $\EV$ & $\EH$ & $\EV$ & $\EH$ & $\EV$\\
\midrule
Median of views (memoryless) & .3770 & \textbf{.2409} & .3797 & \textbf{.2409} & .1615 & .0119 & .1540 & \textbf{.0119}\\
Block MAP regime       & .3104 & .2572 & .3247 & .2607 & .0639 & .0177 & .0764 & .0200\\
Hard validity at $0.5$ & .3107 & .2565 & .3214 & .2589 & .0577 & .0169 & .0715 & .0187\\
RME (average regimes) & \textbf{.2901} & .2527 & \textbf{.2972} & .2530 & \textbf{.0424} & \textbf{.0117} & \textbf{.0514} & .0124\\
\bottomrule
\end{tabular}
\end{table}

Table~\ref{tab:recursive} is the main test of causal-state maintenance. Each
method receives one clean encoding at $t=0$. After that it sees only the
incoming views and its own state estimate, whose mean and variance it
propagates through the frozen transition with the same Monte Carlo draws. The
methods share the evidence, the scale, the access prior, and the propagation.
They differ only in the decision rule. RME averages over access regimes, Block
MAP commits to the most probable regime, and hard validity keeps the views
whose posterior validity is at least 0.5. Recursive RME has the lowest hidden
error in every column. Across the four columns, its mean hidden error is lower
by 0.083--0.119 (22--74\%) than that of the memoryless median, and by
0.015--0.028 (7--34\%) than those of the two hard decisions. It is also lower
in each of the eight representations and for both replacement types (paired intervals in
Appendix~\ref{app:res_regime}). Figure~\ref{fig:reference_recursive}b shows
that the advantage over the median holds at every frame of a hidden block,
and that on Voronoi it grows as the block collects evidence. The result does
not depend much on the assumed access probability. Over assumed values of $p$
from 0.6 to 0.95, RME's mean hidden error changes by at most 7.5\% and stays
below that of hard validity in every representation
(Appendix~\ref{app:reb_boundaries}).

Frames where all views are valid show a second difference. Under recursion,
hard decisions also raise the all-valid error relative to RME, by 1.5--3\% on
Pong and by 44--61\% on Voronoi. RME matches the median on Voronoi and costs
0.012 (5\%) on Pong, the backbone with the weakest full-observation probes
($R^2$ from 0.69 to 0.88). Splitting the hidden frames by the number of valid
views shows where the gain comes from (Appendix~\ref{app:res_strata}). When
only one view is valid, RME reduces the error substantially in every
representation. When two views agree, the median is slightly better. RME helps
most when the valid evidence is in the minority.

\begin{table}[t]
\caption{\textbf{One-step updates with the same evidence.} One update from the
clean previous encoding with the calibrated scale; IND replacement, $p=0.8$.
BISCUIT uses its native action-conditioned transition. Lower is better. COH
replacement is in Appendix~\ref{app:res_controls}.}
\label{tab:controls}
\centering
\small
\setlength{\tabcolsep}{4.5pt}
\begin{tabular}{@{}lcccccc@{}}
\toprule
& \multicolumn{2}{c}{CITRIS--Pong} & \multicolumn{2}{c}{CITRIS--Voronoi} & \multicolumn{2}{c}{BISCUIT--Arm-Voronoi}\\
\cmidrule(lr){2-3}\cmidrule(lr){4-5}\cmidrule(lr){6-7}
One-step update & $\EH$ & $\EV$ & $\EH$ & $\EV$ & $\EH$ & $\EV$\\
\midrule
RME (average regimes) & \textbf{.2570} & .2433 & \textbf{.0326} & .0116 & \textbf{.0424} & .0146\\
Block MAP regime & .2613 & .2437 & .0409 & .0116 & .0484 & .0153\\
Hard validity at $0.5$ & .2610 & .2437 & .0378 & .0116 & .0474 & .0151\\
Frame MAP regime & .2793 & .2461 & .0645 & .0116 & .0630 & .0137\\
$\chi^2$ innovation gate, 99\% & .2913 & .2565 & .1010 & .0147 & .0967 & .0199\\
Local Student-$t$, $\nu=4$ & .2961 & \textbf{.2418} & .0991 & .0116 & .0750 & \textbf{.0119}\\
\bottomrule
\end{tabular}
\end{table}

Table~\ref{tab:controls} repeats the comparison for single updates from the
clean previous encoding. It adds classical robust updates and a second
backbone, BISCUIT. RME again has the lowest hidden error in every column, and
hard validity loses to it on all 13 representations and systems for both
replacement types. The gap is much smaller in one step. With IND replacement,
hard decisions exceed RME's hidden error by 0.004 on Pong and by 0.005--0.008
on Voronoi, compared with 0.020--0.021 and 0.015--0.022 under recursion. On
CITRIS they also match RME on all-valid frames. On CITRIS, committing to
one regime costs about three to five times more when the state is maintained
recursively. This fits the view that each wrong
commitment is carried forward in the maintained state. In known coordinates
with true scales, the cost grows only 1.5 to 1.9 times
(Appendix~\ref{app:reb_scm}). A $\chi^2$ gate and a local Student-$t$ update
judge each encoding by its own innovation, that is, by its distance from the
prediction. RME also checks whether the encodings agree with each other. Both
robust updates fall behind on hidden frames, although the Student-$t$ update
has the lowest all-valid error on Pong and BISCUIT. Under recursion they fall
further behind. RME's mean hidden error is 30--78\% lower than that of the
$\chi^2$ gate and 17--72\% lower than that of the Student-$t$ update, and it is
lower in every representation (Appendix~\ref{app:reb_filters}).

\subsection{What causal-state maintenance requires}
\label{sec:exp_why}

\begin{table}[t]
\caption{\textbf{Requirements for maintaining a learned causal state.} Lower is better;
means over three Pong and five Voronoi representations; $p=0.8$. (A) One update
from the clean previous encoding, IND replacement; access validity is ignored,
inferred, or read from the true access labels, and the scale is a universal
constant or calibrated to the representation. (B) Recursive RME from one clean
encoding; point estimate: the previous estimate is fed back as if exact;
propagated: its uncertainty is pushed through the learned transition. COH in
panel A gives the same ordering (Appendix~\ref{app:res_anchored}).}
\label{tab:anchored}
\centering
\small
\begin{tabular}{@{}lllcccc@{}}
\multicolumn{7}{@{}l}{\textbf{A.} One update}\\
\toprule
& & & \multicolumn{2}{c}{CITRIS--Pong} & \multicolumn{2}{c}{CITRIS--Voronoi}\\
\cmidrule(lr){4-5}\cmidrule(lr){6-7}
Update & Validity & Scale $r$ & $\EV$ & $\EH$ & $\EV$ & $\EH$\\
\midrule
Median of views & -- & -- & .2409 & .3770 & .01189 & .1614\\
Precision-weighted, all views & ignored & calibrated & .2404 & .4828 & .01158 & .3036\\
RME & inferred & fixed $0.49$ & .2615 & .2891 & .04599 & .1003\\
RME & inferred & calibrated & .2433 & \textbf{.2570} & .01159 & \textbf{.0326}\\
\midrule
Validity-informed update & given & calibrated & .2404 & .2431 & .01158 & .0149\\
\bottomrule
\end{tabular}

\vspace{6pt}
\setlength{\tabcolsep}{3.4pt}
\begin{tabular}{@{}llcccccccc@{}}
\multicolumn{10}{@{}l}{\textbf{B.} Recursive maintenance}\\
\toprule
& & \multicolumn{2}{c}{Pong, IND} & \multicolumn{2}{c}{Pong, COH} & \multicolumn{2}{c}{Voronoi, IND} & \multicolumn{2}{c}{Voronoi, COH}\\
\cmidrule(lr){3-4}\cmidrule(lr){5-6}\cmidrule(lr){7-8}\cmidrule(lr){9-10}
Scale $r$ & Previous state & $\EH$ & $\EV$ & $\EH$ & $\EV$ & $\EH$ & $\EV$ & $\EH$ & $\EV$\\
\midrule
fixed $0.49$ & point estimate & .4011 & .3312 & .4128 & .3396 & .2070 & .1046 & .2332 & .1122\\
fixed $0.49$ & propagated & .3723 & .2933 & .3811 & .2956 & .1384 & .0453 & .1577 & .0466\\
calibrated & point estimate & .3184 & .2730 & .3174 & .2691 & .0605 & .0209 & .0789 & .0292\\
calibrated & propagated & \textbf{.2901} & .2527 & \textbf{.2972} & .2530 & \textbf{.0424} & .0117 & \textbf{.0514} & .0124\\
\bottomrule
\end{tabular}
\end{table}

\begin{table}[t]
\caption{\textbf{Relaxing the protocol.} Recursive $\EH$ on CITRIS--Voronoi,
IND replacement, five representations; lower is better. Each row changes one
assumption of Table~\ref{tab:recursive}. The last two rows use new masks in
which views share their access state with probability 0.5 and are not
comparable with the rows above. Paired intervals over whole representations.
Without boundaries, RME also wins in 3/3 Pong representations for both
replacements (Appendix~\ref{app:reb_boundaries}).}
\label{tab:robustness}
\centering
\small
\setlength{\tabcolsep}{3.5pt}
\begin{tabular}{@{}lcccc@{}}
\toprule
Condition & RME & Hard validity & Hard $-$ RME [95\% CI] & RME wins\\
\midrule
Main setting (known block boundaries) & .0424 & .0577 & $+.0153$ $[.0109,.0197]$ & 5/5\\
No boundary input (constant hazard $0.25$) & .0536 & .0710 & $+.0174$ $[.0143,.0206]$ & 5/5\\
Common-error channel fitted on training data & .0427 & .0576 & $+.0148$ $[.0118,.0182]$ & 5/5\\
Independent pixel noise per view & .0464 & .0617 & $+.0153$ $[.0104,.0203]$ & 5/5\\
Donors approximately matched to $P(C^k\mid C^{-k})$ & .0473 & .0716 & $+.0243$ $[.0189,.0306]$ & 5/5\\
Views lose access together, 8-frame blocks & .1016 & .1274 & $+.0259$ $[.0173,.0343]$ & 5/5\\
Views lose access together, 16-frame blocks & .0747 & .0945 & $+.0198$ $[.0149,.0241]$ & 5/5\\
\bottomrule
\end{tabular}
\end{table}

RME itself is the regime average of Eq.~\ref{eq:rme}. The ablations ask what
else is needed to apply this update reliably in learned causal coordinates.
Table~\ref{tab:anchored}A isolates one update from the clean previous encoding.
An update that ignores access validity trusts every donor. With the calibrated
scale, its hidden error reaches 0.304 on Voronoi, almost twice the median's
0.161. Inferring validity is not enough on its own either. In coordinates with
arbitrary units, one fixed scale for all coordinates gives the wrong relative
weight to prediction and encoding. With $r=0.49$, RME rejects donors but gives
the prediction too much weight, and on frames where every view is valid its
error is 0.046 against the median's 0.012. With the scale calibrated to the
representation, RME nearly matches the median on all-valid frames and reduces
the hidden error by 32\% on Pong and 80\% on Voronoi.
Appendix~\ref{app:calibration} gives the calibration details and validity
diagnostics.

Recursive maintenance adds one more requirement, because the previous state is
estimated, not observed. In Table~\ref{tab:anchored}B, the calibrated scale
and uncertainty propagation each reduce the recursive hidden error. Together
they give the lowest mean hidden error in every column. With the calibrated
scale, propagation lowers the mean hidden error by a further 0.018--0.028
across the four columns, and it lowers the error in every seed. With a fixed scale and
point-estimate feedback, recursive RME is worse than the memoryless median in
every column. Propagation improves the weighting, but the propagated variance
tracks only short-term error. It misses the slow growth of error over long
horizons and should not be read as calibrated uncertainty
(Appendix~\ref{app:res_recursive}).

\paragraph{Causal-factor alignment.}
TCO assigns access per factor, so RME shares one regime across the
coordinates of each learned causal factor. With observations, dynamics,
calibration, and inference held fixed, the learned partition gives about
30\% lower hidden error than size-matched shuffled partitions on
CITRIS--Voronoi. It is better in all five representations under both
replacement policies (Appendix~\ref{app:res_grouping}). We also tried
groupings learned without access labels, from the dependence between
coordinates in training encodings. The closest of them, grouping by mutual
information, is within about 1\% of the learned partition on Pong, and the
learned partition is 6--8\% lower on Voronoi. Against one regime shared by all
coordinates, the learned partition is 32--76\% lower
(Appendix~\ref{app:reb_grouping}).

\paragraph{Evidence boundary.}
On native single-view DMS, RME's hidden error is higher than that of the
dynamics prior in all five seeds, because the available evidence does not
separate a change of state from a change of access. Its aggregate $R^2$ is
slightly higher (0.582 against 0.572). Three synchronized views give a modest
gain ($0.746\!\rightarrow\!0.726$; Appendix~\ref{app:res_dms}). CITRIS with one
view shows the same pattern (Appendix~\ref{app:reb_single}). RME can only
combine the information that the views contain.

\section{Discussion}
\label{sec:discussion}

\paragraph{What TCO adds to CRL.}
Temporal CRL is usually judged by the causal variables and dynamics it
identifies under full observation. TCO adds a second requirement. The learned
causal state should stay accurate when perceptual access changes and the
causal state itself does not. Our experiments show that this needs more than
identifiable factors and dynamics. The update must respect the scale of the
learned representation. It must also keep two kinds of uncertainty apart:
uncertainty about the state, and uncertainty about whether the current
evidence still refers to that state. The difference matters most under
recursion. Turning the uncertainty about access into a hard decision costs
little in a single update, but under recursion a wrong decision becomes part
of the maintained state. Each step of the chain in
Section~\ref{sec:introduction} appears in the data. Retraining the encoder
does not remove the loss (Table~\ref{tab:access}B). A reference score stops
ranking corrections when no reference is valid
(Figure~\ref{fig:reference_recursive}a). An update that ignores access
validity trusts the donors, recursion with point estimates drifts
(Table~\ref{tab:anchored}), and recursive hard decisions fall behind regime
averaging (Table~\ref{tab:recursive}).

\paragraph{Limits of the current setting.}
RME fails in two cases. When no view is valid, updating is worse than keeping
RME's own prediction in all four main settings, and a larger prior on this case
reduces the harm but does not remove it. When views lose access together and
show the same wrong evidence, hard decisions or robust gating can do better
than RME. A prior that allows correlated loss of access and a regime for shared
replacements are natural next steps. Our interventions also differ from real
occlusion. They replace evidence in a controlled way, whereas physical
occlusion also removes and distorts evidence and can change the access of
several factors at once. These limits concern RME and our benchmarks. The
separation of causal state from perceptual access in Section~\ref{sec:tco} does
not depend on them.

\section{Conclusion}
\label{sec:conclusion}

Recovering causal factors and maintaining their states are different problems:
CRL can identify a causal state and its dynamics without identifying whether
current evidence should update that state. When perceptual access changes, a
faithful encoder reports the wrong thing, and under conditionally matched
replacement, a single frame cannot reveal whether the factor was replaced.
Treating factor-wise perceptual access as a latent regime, aligning that regime
with the learned causal factors, marginalizing the corresponding state updates,
and respecting the scale and uncertainty of the learned representation lets a
frozen temporal CRL model maintain its causal state from a single clean start.
We suggest judging temporal causal representations not only by the factors they
recover, but also by how their beliefs respond when evidence changes.

\subsection*{AI use statement}
Generative AI tools were used to assist with research ideation and critique,
theoretical discussion, feedback on experimental design, software implementation
and debugging, analysis checking and result interpretation, literature
organization, figure and table preparation, and manuscript refinement.
The authors made the research decisions, evaluated the experimental evidence,
reviewed AI-assisted claims and artifacts, and take full responsibility for the
content of this paper.

\subsection*{Reproducibility statement}
The appendix documents the benchmark construction, causal sanity checks,
model and data sources, experimental configurations, seed protocol,
information available to each estimator, metric definitions, and paired
statistical comparisons. The implementation and scripts for reproducing
the reported tables and figures from the saved per-seed results will be
made publicly available at a later stage.

\bibliography{references}
\bibliographystyle{tmlr}

\appendix

\section{Theory}
\label{app:theory}

All statements concern a fixed learned representation and the measurement
model stated with each result.

\subsection{Faithful encoding under replacement}
\label{app:manipulation}

Let the target factor $C$ be standardized, let $\hat C=h(X)$ be a probe fitted
by least squares, and let $\Rfull$ be its fit on full observations. For a
least-squares fit, $\operatorname{Var}(\hat C)=\operatorname{Cov}(\hat C,C)=\Rfull$,
so $\mathbb{E}(\hat C-C)^2=1-\Rfull$ on accessible frames. On a replaced frame
the encoder reports the donor, $\hat C'=h(X')$ with $X'$ rendered from
$\tilde C$. If $\tilde C$ has the law of $C$ and is independent of it, then
$\operatorname{Var}(\hat C')=\Rfull$ and $\operatorname{Cov}(\hat C',C)=0$, hence
$\mathbb{E}(\hat C'-C)^2=1+\Rfull$. Mixing a fraction $p$ of accessible
frames with $1-p$ replaced frames gives
\begin{equation*}
    1-R^2_{\mathrm{changed}}=p(1-\Rfull)+(1-p)(1+\Rfull)
    \quad\Longrightarrow\quad
    R^2_{\mathrm{changed}}=(2p-1)\,\Rfull .
\end{equation*}
Rendering nonlinearities, cross-factor perturbations of the encoding, and probe
error move the observed values slightly away from this prediction;
Table~\ref{tab:app_manipulation} lists the deviations.

\subsection{Proof of Proposition~\ref{prop:frame}}
\label{app:frame}

Write $C_t^{-k}$ for the other factors. Under $O_t^k=1$,
$X_t=g\bigl((C_t^k,C_t^{-k}),\eta_t\bigr)$; under $O_t^k=0$,
$X_t=g\bigl((\tilde C_t^k,C_t^{-k}),\eta_t\bigr)$. Because $\tilde C_t^k$ is
drawn from the law of $C_t^k$ given $C_t^{-k}$, the pairs
$(\tilde C_t^k,C_t^{-k})$ and $(C_t^k,C_t^{-k})$ have the same joint law, and
$\eta_t$ is independent of both. Hence $X_t$ has the same law under both
values of $O_t^k$. Any score $\phi(X_t)$ then has identical class-conditional
distributions, so its ROC curve is the diagonal and its AUC is $1/2$. By
Bayes' rule, $P(O_t^k=1\mid X_t)=P(O_t^k=1)$. \hfill$\square$

\subsection{Reference identification}
\label{app:reference_identification}

Let $D,U,Z^\star,W\in\mathbb{R}^d$, let $Q\succeq0$ be symmetric, and let the
quadratic losses be integrable. The correction $U$ is fixed before scoring.
Write $W=Z^\star+\xi$ and $a=U-D$. Expanding both scores,
\begin{align*}
    \Gamma&=D^\top QD-U^\top QU+2(U-D)^\top QW,\\
    \Delta&=D^\top QD-U^\top QU+2(U-D)^\top QZ^\star,
\end{align*}
so $\Gamma-\Delta=2a^\top Q\xi$, and $\mathbb{E}[a^\top Q\xi\mid\mathcal{H}]=0$
implies $\mathbb{E}[\Gamma\mid\mathcal{H}]=\mathbb{E}[\Delta\mid\mathcal{H}]$.
This projected orthogonality is weaker than independence. With
$\mathcal{G}=\sigma(Z^\star,D,U,Q)$, the stronger condition
$\mathbb{E}[\xi\mid\mathcal{G}]=0$ gives $\mathbb{E}[\Gamma\mid\mathcal{G}]=\Delta$.

\paragraph{Validity and orthogonality.}
A replaced reference $\tilde W$ drawn independently of $(Z^\star,D,U)$ has
$\mathbb{E}[\langle U-D,\xi\rangle_Q\mid\mathcal{G}]=\langle U-D,\mathbb{E}\tilde W-Z^\star\rangle_Q$,
which is nonzero unless $U=D$ or $\mathbb{E}\tilde W=Z^\star$, so it violates
the condition in general. A valid reference $W=Z^\star+\varepsilon$ satisfies
the stronger condition $\mathbb{E}[\xi\mid\mathcal{G}]=0$ only if its error
is conditionally centered given $(Z^\star,D,U)$; an error shared with the
candidate, such as a common encoding error across replicated renderings,
breaks it. Access validity therefore governs the condition in our benchmarks
without being equivalent to it, and the rank diagnostics of
Figure~\ref{fig:reference_recursive}a measure ranking quality, not
unbiasedness.

\paragraph{Finite references.}
Suppose $m$ references have conditionally independent projected errors
$Y_j=a^\top Q\xi_j$ given $\mathcal{G}$, each sub-Gaussian with
$\mathbb{E}[\exp(\lambda Y_j)\mid\mathcal{G}]\le\exp(\lambda^2\sigma_a^2/2)$.
The averaged score satisfies $\bar\Gamma-\Delta=2m^{-1}\sum_jY_j$, a
sub-Gaussian variable with variance proxy $4\sigma_a^2/m$, so
\begin{equation*}
    \Pr\bigl(|\bar\Gamma-\Delta|\ge u\mid\mathcal{G}\bigr)\le2\exp\!\left(-\frac{mu^2}{8\sigma_a^2}\right).
\end{equation*}
A guarantee on the sign of a single update additionally requires a margin
$|\Delta|>u$.

\paragraph{Two references.}
Direct expansion gives
$(D-W_1)^\top Q(D-W_2)-(U-W_1)^\top Q(U-W_2)=(\Gamma_1+\Gamma_2)/2$.
Removing the reference-reference term does not relax the orthogonality
condition.

\paragraph{\rev{Likelihood-ratio form.}}
\rev{With \(Q=\Sigma^{-1}\), the score is twice a Gaussian log-likelihood ratio,
\(\Gamma=2\bigl[\log\mathcal{N}(W;U,\Sigma)-\log\mathcal{N}(W;D,\Sigma)\bigr]\):
it compares how well the corrected and the uncorrected state explain the
reference. RME weighs access regimes with likelihoods of the same kind
(Appendix~\ref{app:rme}), but over regimes rather than over a fixed candidate.}

\subsection{When a score cannot act as a gate}
\label{app:gate}

\paragraph{Shared anchor.}
Let $D\sim\mathcal{N}(0,a)$, $e\sim\mathcal{N}(0,c)$ and
$N_v,N_w\sim\mathcal{N}(0,b)$ be mutually independent, with $Z^\star=D+e$ and
two replaced measurements $M_v=N_v$, $M_w=N_w$. Each donor is independent of
the target, yet the residuals $r_v=N_v-D$ and $r_w=N_w-D$ share the anchor and
satisfy $\operatorname{Cov}(r_v,r_w)=a$. For the candidate $U=M_v$ scored with
$W=M_w$, the score is $S=2r_vr_w-r_v^2$ and the true benefit is
$\Delta=2r_ve-r_v^2$. Gaussian fourth moments give
$\operatorname{Cov}(r_vr_w,r_v^2)=2a(a+b)$ and
$\operatorname{Var}(r_v^2)=2(a+b)^2$, while every term involving $e$ vanishes.
Therefore
\begin{equation*}
    \operatorname{Cov}(S,\Delta)=-4a(a+b)+2(a+b)^2=2(a+b)(b-a),
\end{equation*}
which is negative whenever $a>b$: agreement between two invalid views then
predicts harm, not benefit.

\paragraph{Decision ambiguity.}
Take identical evidence $D=0$, $M=m\neq0$ in two worlds: $Z^\star=0$ with an
invalid $M$, and $Z^\star=m$ with a valid $M$. An estimator that sees only this
evidence returns the same $x$ in both worlds, with worst-case squared error
$\max\{x^2,(x-m)^2\}\ge m^2/4$, attained at $x=m/2$; Jensen's inequality
extends the bound to randomized estimators. Additional channels, such as
synchronized measurements, are what separate the two worlds.

\paragraph{Selection.}
Two candidates with zero true benefit and independent Rademacher scores
$\Gamma_1,\Gamma_2$ have unbiased scores, yet
$\mathbb{E}[\max(\Gamma_1,\Gamma_2)]=1/2$. Scores stay unbiased only for
candidates fixed before scoring, or when an independent reference evaluates
the selected candidate.

\subsection{RME: likelihood, variance, and algorithm}
\label{app:rme}

For pattern $s$ with valid set $J_s=\{v:s_v=1\}$, the valid measurements share
one state. Integrating $Z_t\sim\mathcal{N}(D_t,q_t)$ gives the coordinate
likelihood
\begin{equation*}
    \ell_t(s)=\mathcal{N}\!\left(M_{t,J_s};\,D_t\mathbf{1},\;rI+q_t\mathbf{1}\mathbf{1}^\top\right)
    \prod_{v\notin J_s}\mathcal{N}\!\left(M_t^v;\,m_0,\,\sigma_0^2+r\right),
\end{equation*}
with the valid factor equal to one when $J_s$ is empty. The rank-one term
carries the shared state uncertainty; the determinant lemma and the
Sherman--Morrison formula evaluate it in $O(|J_s|)$. Coordinate likelihoods
multiply within a factor group, which shares one pattern. For each factor and
block, the implementation (i) initializes log weights with $\log\pi(s)$;
(ii) adds the integrated log likelihood of each new frame in the block prefix;
(iii) normalizes by log-sum-exp and returns $\hat Z_t$ and $P_t$ from
Eqs.~\ref{eq:regime_weight}--\ref{eq:rme_variance}. With three views there
are eight patterns, and the cost per block is proportional to
$2^V L V d_g$ for a group of $d_g$ coordinates. No score threshold and no
access label enter the weights.

\paragraph{Uncertainty of the maintained state.}
The weights of Eq.~\ref{eq:regime_weight} also give the posterior variance of the
maintained causal state by the law of total variance,
\begin{equation}
    P_t=\sum_{s} w_t(s)\left[(1/q_t+|s|/r)^{-1}+\bigl(\mu_t(s)-\hat Z_t\bigr)^2\right],
    \label{eq:rme_variance}
\end{equation}
which the recursive update propagates to the next step.

\paragraph{Recursive algorithm.}
Algorithm~\ref{alg:rme} states the recursive update for one factor group.
The anchored protocol replaces step~2 by the prediction from the clean
previous encoding, $D_t=F(M_{t-1}^{\mathrm{clean}},U_{t-1})$, with
$q_t=q_{\mathrm{res}}$.

\begin{algorithm}[h]
\caption{Recursive RME for one factor group}
\label{alg:rme}
\small
\begin{algorithmic}[1]
\REQUIRE frozen encoder $E_\theta$ and transition $F$; calibrated $r$ and residual variance $q_{\mathrm{res}}$; nominal $p$; block length $L$; clean initial encoding $\hat Z_0$ with $P_0=r$
\FOR{$t=1,2,\ldots$}
\STATE Draw 32 antithetic pairs $z^{(i)}\sim\mathcal{N}(\hat Z_{t-1},P_{t-1})$; set $D_t\leftarrow\operatorname{mean}_i F(z^{(i)},U_{t-1})$ and $q_t\leftarrow\operatorname{Var}_i F(z^{(i)},U_{t-1})+q_{\mathrm{res}}$
\STATE Encode the synchronized views: $M_t^v\leftarrow E_\theta(X_t^v)$ for $v=1,\ldots,V$
\STATE \textbf{if} $t$ starts a block \textbf{then} set $\log w(s)\leftarrow\log\pi(s)$ for all $s\in\{0,1\}^V$
\STATE For every pattern $s$: $\log w(s)\leftarrow\log w(s)+\log\ell_t(s)$ and compute $\mu_t(s)$
\STATE Normalize $w$; output $\hat Z_t=\sum_s w(s)\mu_t(s)$ and $P_t$ from Eq.~\ref{eq:rme_variance}
\ENDFOR
\end{algorithmic}
\end{algorithm}

\paragraph{Posterior mean.}
For conditioning information $Y$ and $\mu=\mathbb{E}[Z\mid Y]$ under the channel
model, every $Y$-measurable $a$ satisfies
$\mathbb{E}[\|a-Z\|_Q^2\mid Y]=\|a-\mu\|_Q^2+\operatorname{tr}\{Q\operatorname{Cov}(Z\mid Y)\}$.
The average over patterns therefore minimizes conditional quadratic risk under
the model, whereas the most probable pattern need not. This statement concerns
one update given its prediction $(D_t,q_t)$. The recursive algorithm is an
assumed-density approximation \citep{sarkka2013filtering}: after every frame
it collapses the regime mixture to its mean and diagonal variance, and the
regime weights of later frames in the block are computed from these collapsed
predictions. Exact inference under the model would carry a regime-conditioned
state posterior for each access pattern through the block; the collapse
discards the dependence between the state history and the regime. The regime
weights are therefore weights of this approximate model, and the optimality
statement does not extend to the recursive algorithm as a whole. An invertible affine
reparameterization $z'=Az+b$ with $Q'=A^{-\top}QA^{-1}$ preserves all quadratic
comparisons.

\section{Benchmarks, calibration, and information access}
\label{app:benchmarks}

\subsection{Access interventions and units}
\label{app:access_interventions}

A carrier replacement changes the rendered evidence for one factor while
leaving the stored causal trajectory and transition inputs unchanged.
IND replacement independently resamples the donor value at each frame from
the factor's empirical pool, whereas COH replacement copies a temporally
coherent segment from another trajectory. We avoid calling IND replacement
i.i.d., because the empirical donor pool can retain cross-factor dependence.

Each view receives its own replacement mask with marginal access probability
$p=0.8$, held constant within four-frame blocks. Pong masks hide a fixed
20\% of blocks per factor and view, whereas Voronoi masks threshold separately
seeded block-level uniform variables. Methods compared within a representation
share the same underlying states, masks, and donors.

\begin{figure}[t]
    \centering
    \includegraphics[width=\linewidth]
    {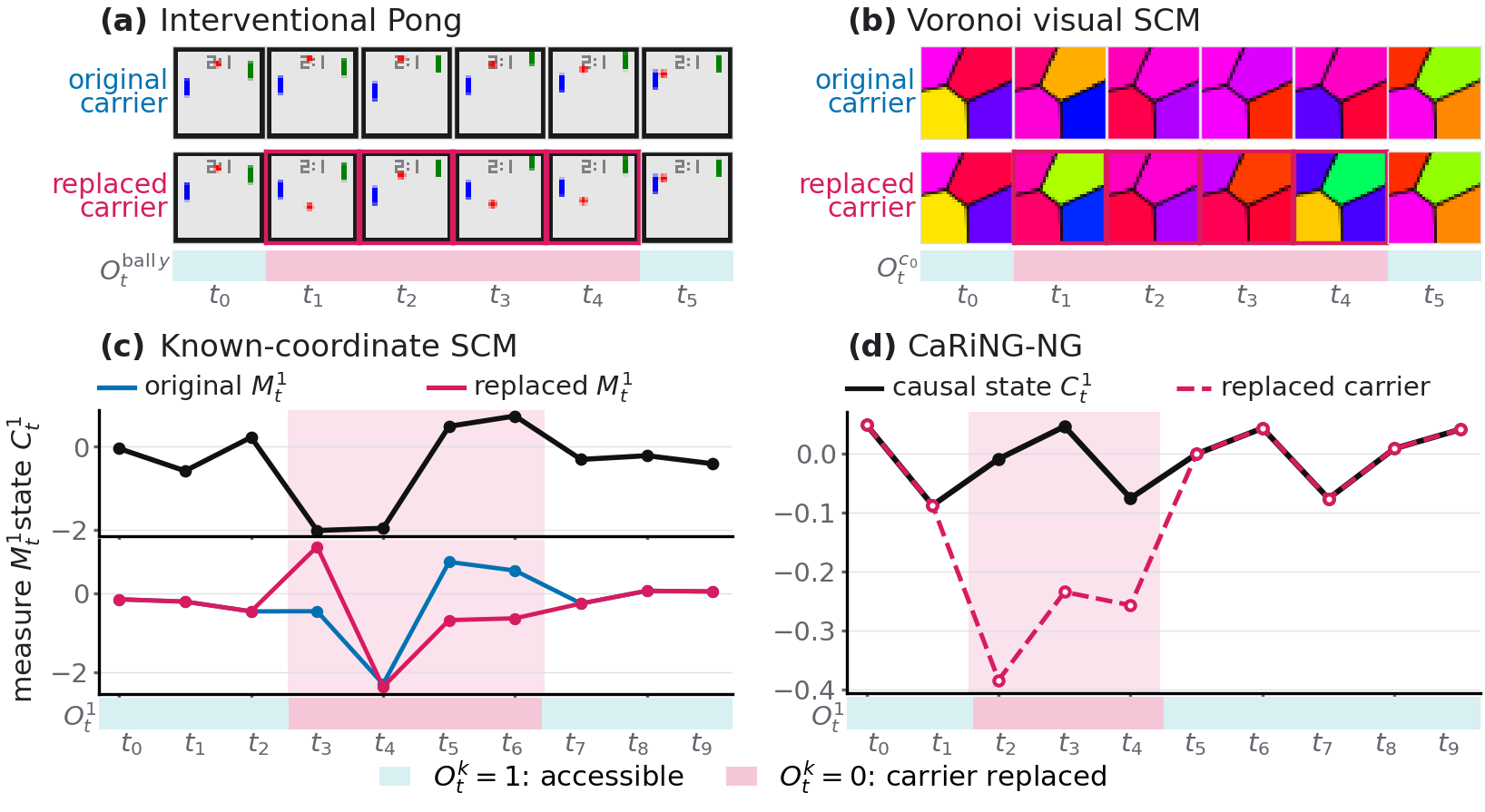}
    \caption{\textbf{Representative factor-wise perceptual-access interventions.}
    TCO interventions change the observation carrier of a selected causal
    factor while leaving its underlying causal trajectory and transition
    inputs unchanged. Shaded intervals denote $O_t^k=0$; outside them,
    $O_t^k=1$. Panels (a)--(b) show carrier replacement in visual systems,
    panel (c) separates the unchanged causal state from its replaced
    measurement in known causal coordinates, and panel (d) shows the same
    state--carrier distinction for CaRiNG-NG.}
    \label{fig:access_interventions}
\end{figure}

Figure~\ref{fig:access_interventions} illustrates representative realizations
of this intervention principle. In every case, the causal state continues to
follow its original trajectory while only the factor-specific observation
carrier is replaced during $O_t^k=0$.

BISCUIT uses the same carrier-level Voronoi intervention principle, while DMS
applies the analogous access manipulation through its native or repeated-view
measurement interface. Table~\ref{tab:benchmarks} summarizes the role and unit
of replication of each benchmark.

\begin{table}[t]
\caption{Benchmarks, their role, and the unit of replication.}
\label{tab:benchmarks}
\centering
\small
\begin{tabular}{@{}lll@{}}
\toprule
System & Role & Unit\\
\midrule
CITRIS--Pong
& visual coordinates, fitted transition
& 3 representation seeds\\
CITRIS--Voronoi
& four factors, fitted transition
& 5 representation seeds\\
BISCUIT--Arm-Voronoi
& six factors, native action prior
& 5 independent systems\\
CaRiNG--NG
& non-invertible observation
& 5 training seeds\\
DMS
& single-view and repeated-view interfaces
& 5 seeds, fixed generator\\
Known-coordinate SCM
& inference without representation learning
& 5 simulation seeds\\
\bottomrule
\end{tabular}
\end{table}

\subsection{Backbones and qualification}

\paragraph{CITRIS.}
Encoders and factor assignments are frozen. The three Pong representations
(seeds 42--44) reach full-observation probe $R^2$ of 0.877, 0.698 and 0.694
against a qualification threshold of 0.65; the angle's sine and cosine count
as one of five factors. Two additional Pong trainings did not qualify: seed 45
assigns no latent to one factor, and seed 46 fails the separation gate. Pong
uses at most 20{,}000 training and 5{,}000 test examples. Voronoi uses four
factors, temporal edge probability 0.5, no instantaneous edges, single-target
interventions and two flow layers; trajectories have 30{,}000, 3{,}000 and
3{,}000 steps for training, validation and test. CITRIS uses eight latents,
hidden width 32, batch size 512, learning rate $10^{-3}$, 200 epochs, and a
100-epoch causal encoder. Transitions are 96-tree ExtraTrees regressors fitted
on training encodings; probes are ridge regressions with regularization 1.

\paragraph{BISCUIT.}
Arm-Voronoi has six factors and two-dimensional actions with unknown
interaction targets. Five independently generated systems (150{,}000
examples, temporal edge probability 0.4, two flow layers) are trained with 12
latents, hidden width 32, batch size 256, learning rate $10^{-3}$ and 100
epochs. Qualification requires probe $R^2\ge0.95$; the systems reach grouped
$R^2$ $0.9888\pm0.0038$, held-out probe $R^2$ $0.9849\pm0.0028$ and interaction
F1 $0.9929\pm0.0007$. RME uses the native action-conditioned prior mean and
variance.

\paragraph{CaRiNG.}
Five seeds reach MCC $0.9066\pm0.0100$ under the official protocol. The
target-hidden $R^2$ is $0.802\pm0.022$ under full access and
$-0.802\pm0.056$ and $-0.805\pm0.119$ under the two donor policies. Training on
a 40{,}000-example partial-access mixture gives $-0.607\pm0.067$ and
$-0.614\pm0.074$; a supervised GRU gives $0.679\pm0.019$ and $0.575\pm0.020$.

\paragraph{DMS.}
The mechanism-sparsity backbone uses five training seeds on one fixed
generator with 20-dimensional observations and two-frame trajectories. The
native interface offers one measurement of the second frame and a
full-observation first frame. The repeated interface renders three
synchronized views of the second frame through the fixed decoder with
independent renderer noise; RME uses $L=1$. The selected configuration uses
the true latent dimension (10) and the true temporal edge count (55) as
structural hyperparameters.

\paragraph{Known-coordinate SCM.}
Three factors follow $C_t^1=0.75C_{t-1}^1+I_t^1+\epsilon_t^1$,
$C_t^2=0.55C_{t-1}^2+0.35\tanh(C_{t-1}^1)+I_t^2+\epsilon_t^2$ and
$C_t^3=0.50C_{t-1}^3+0.30\sin(C_{t-1}^2)+I_t^3+\epsilon_t^3$, with innovation
standard deviation 0.7, interventions with probability 0.08 and scale 0.8, and
measurement noise 0.7. Seeds 542--546 each provide 80 episodes of 192 frames.

\subsection{Scale calibration and uncertainty propagation}
\label{app:calibration}

\paragraph{Measurement scale.}
For each CITRIS representation, 4{,}096 training frames at evenly spaced
indices are encoded 16 times by sampling the frozen encoder posterior and
passing each sample through the trained flow. Samples are normalized with the
training latent mean and standard deviation used by RME, and
$r_j=\max\{\operatorname{median}_t\operatorname{Var}_s[z_j\mid x_t],10^{-4}\}$.
The estimate ranges from $2.7\times10^{-4}$ to $1.4\times10^{2}$ across Pong
coordinates and from $4.3\times10^{-3}$ to $6.1\times10^{2}$ across Voronoi
coordinates. BISCUIT uses the same posterior-sampling principle with 16
samples on 4{,}096 training frames. The invalid channel uses the training
latent moments plus $r$.

\paragraph{Process scale.}
The transition residual variance $q$ is estimated from five contiguous
out-of-fold partitions of the training trajectory, conditioned on the
intervention regime when at least 32 examples are available, and floored at
$10^{-4}$.

\paragraph{Propagation.}
At each step, 32 standard normal vectors and their negatives define 64
particles $\hat Z_{t-1}+\epsilon\odot P_{t-1}^{1/2}$ for every propagating
method. All particles pass through the frozen transition in one call with the
known intervention input; $D_t$ is the particle mean and $q_t$ is the particle
variance plus the residual variance. Random numbers are shared across the
compared conditions of a seed, and the recursion starts from $P_0=r$. Fixed-precision and validity-informed updates
propagate their analytical posterior variance; the median is memoryless.

\subsection{Information available to each method}
\label{app:access}

\begin{table}[h]
\caption{Information available to each method. An anchor is a clean encoding
of the previous frame. No method receives future frames.}
\label{tab:app_access}
\centering
\small
\setlength{\tabcolsep}{4pt}
\begin{tabular}{@{}lcccc@{}}
\toprule
Method & Measurements & Clean anchor & Propagated var. & Access labels\\
\midrule
Median / mean of views & current & -- & -- & no\\
Dynamics only & none & anchored or $t{=}0$ & -- & no\\
Precision-weighted, all views & current & anchored or $t{=}0$ & recursive & no\\
RME update & block prefix & anchored or $t{=}0$ & recursive & no\\
MAP, hard, $\chi^2$, $t$ (one step) & current or prefix & anchored & -- & no\\
MAP, hard (recursive) & block prefix & $t{=}0$ & recursive & no\\
Validity-informed & valid current views & anchored or $t{=}0$ & recursive & yes\\
Supervised GRU & 1 or 3 views, history & -- & -- & no (state labels)\\
\bottomrule
\end{tabular}
\end{table}

\subsection{Metrics and uncertainty}

For factor $k$, let $H_{tk}=1$ if at least one view misses the factor at time
$t$ and $V_{tk}=1-H_{tk}$. The any-hidden error $\EH$ averages squared error
over $H_{tk}=1$ and the all-valid error $\EV$ over $V_{tk}=1$, both in
standardized factor coordinates through probes fitted on training data, then
averaged over factors. Any-hidden frames may still contain two valid views.
Intervals resample whole representations or systems with replacement, pair
methods within each unit, and use percentile endpoints; frames are never
treated as independent units.

\section{Additional results}
\label{app:results}

\subsection{Anchored update}
\label{app:res_anchored}

\begin{table}[h]
\caption{One-step update from the clean previous encoding, both replacement
types. Means over three Pong and five Voronoi representations; $\EV$ / $\EH$.}
\label{tab:app_anchored}
\centering
\small
\begin{tabular}{@{}lcccc@{}}
\toprule
Update & Pong, IND & Pong, COH & Voronoi, IND & Voronoi, COH\\
\midrule
Median of views & .2409 / .3770 & .2409 / .3798 & .01189 / .1614 & .01189 / .1540\\
RME update, $r=0.49$ & .2615 / .2891 & .2615 / .2895 & .04599 / .1003 & .04582 / .1022\\
RME update, calibrated & .2433 / .2570 & .2432 / .2588 & .01159 / .03262 & .01162 / .03434\\
Validity-informed, calibrated & .2404 / .2431 & .2402 / .2435 & .01158 / .01492 & .01159 / .01487\\
\bottomrule
\end{tabular}
\end{table}

Calibration lowers the paired hidden error of the RME update by 0.0321 on Pong
IND (95\% interval $[0.0285,0.0372]$, 3/3 seeds) and by 0.0677 on Voronoi IND
($[0.0647,0.0702]$, 5/5), and its all-valid error by 0.0182 and 0.0344.
Aggregate $R^2$ rises by 0.026 and 0.061. With the fixed scale, the
fixed-precision and validity-informed updates already pay an all-valid error
of 0.0434 on Voronoi IND, against 0.0119 for the median; with the calibrated
scale both reach 0.0116. The macro AUROC of the RME validity posterior rises
from 0.857 to 0.913 on Pong IND and from 0.897 to 0.996 on Voronoi IND (COH:
0.806 to 0.907 and 0.880 to 0.994). A sweep over scalar multiples of 0.49, fixed
before execution, never reaches the coordinate-wise estimate: its smallest value,
$0.49\times0.125$, gives $\EV/\EH=0.0149/0.0502$ on Voronoi IND and
$0.2458/0.2628$ on Pong IND.

\subsection{Recursive maintenance}
\label{app:res_recursive}

\begin{table}[h]
\caption{Recursive $2\times2$ ablation: aggregate $R^2$ / $\EH$ / $\EV$. Point
estimate: the previous estimate is fed back as if exact. The median row is
memoryless.}
\label{tab:app_recursive}
\centering
\small
\setlength{\tabcolsep}{4pt}
\begin{tabular}{@{}lcccc@{}}
\toprule
Update & Pong, IND & Pong, COH & Voronoi, IND & Voronoi, COH\\
\midrule
$r=0.49$, point estimate & .629 / .401 / .331 & .619 / .413 / .340 & .815 / .207 / .105 & .796 / .233 / .112\\
$r=0.49$, propagated & .664 / .372 / .293 & .658 / .381 / .296 & .891 / .138 / .045 & .879 / .158 / .047\\
calibrated, point estimate & .701 / .318 / .273 & .703 / .317 / .269 & .952 / .061 / .021 & .936 / .079 / .029\\
calibrated, propagated & .726 / .290 / .253 & .722 / .297 / .253 & .968 / .042 / .012 & .962 / .051 / .012\\
\midrule
Median of views & -- / .377 / .241 & -- / .380 / .241 & -- / .162 / .012 & -- / .154 / .012\\
\bottomrule
\end{tabular}
\end{table}

Against the median, recursive RME with the calibrated scale and propagated
uncertainty reduces hidden error by 0.0868 on Pong IND ($[0.0799,0.1002]$, 3/3),
0.0825 on Pong COH ($[0.0775,0.0911]$, 3/3), 0.1191 on Voronoi IND
($[0.1103,0.1287]$, 5/5) and 0.1026 on Voronoi COH ($[0.0987,0.1062]$, 5/5).
With the calibrated scale, propagation reduces hidden error by 0.0283, 0.0202,
0.0181 and 0.0275 in the same order, winning in every seed. The all-valid
difference to the median is $+0.0119$ on Pong IND ($[0.0037,0.0201]$),
$+0.0120$ on Pong COH ($[0.0055,0.0194]$), $-0.0002$ on Voronoi IND
($[-0.0004,-0.0001]$, 5/5) and $+0.0005$ on Voronoi COH ($[-0.0001,0.0014]$).

\paragraph{Error by block position and by sequence age.}
With IND replacement, hidden error of recursive RME at positions 0--3
of a hidden block is 0.286, 0.289, 0.296 and 0.291 on Pong (median 0.383,
0.375, 0.371, 0.380) and 0.0536, 0.0465, 0.0378 and 0.0321 on Voronoi (median
0.175, 0.166, 0.148, 0.156). Using the full-observation encoding as a proxy
target, the mean propagated variance on Pong IND is 0.316 at ages 1--8 and 0.311
beyond age 512, while the squared one-step prediction error rises from 0.245 to
0.496; on Voronoi the variance moves from 0.427 to 0.430 while the error rises
from 0.304 to 0.429. The propagated variance therefore tracks local
uncertainty but not the slow growth of error over long horizons.

\subsection{Recursive same-evidence controls}
\label{app:res_regime}

The recursive controls use exactly the evidence of recursive RME: the same
frozen encodings, masks, donors, calibrated scale, residual variance, access
prior, block-prefix likelihood, and Monte Carlo draws. Each control feeds back
its own mean and diagonal variance through the frozen transition, with the same particles as RME; at the first step all three methods have identical predictive means and variances, which every run checks. Block MAP
takes the regime-conditioned update $\mu_t(s^\star)$ and conditional variance
of the most probable pattern $s^\star$ of the current block prefix; hard
validity thresholds RME's marginal validity probabilities at 0.5 and applies a
precision-weighted update to the retained views, with its analytical posterior
variance. No test state or access label enters any update. The RME latent
predictions in this comparison coincide exactly with those of the recursive
ablation (maximum absolute difference 0 over all 16 seed--replacement runs),
so Tables~\ref{tab:recursive} and~\ref{tab:anchored}B share one RME row.

\begin{table}[h]
\caption{Recursive same-evidence controls: hidden-error difference, control
minus RME, with 95\% intervals from 20{,}000 resamples of whole
representations. Positive values favor RME, which wins in 3/3 Pong and 5/5
Voronoi representations in every cell.}
\label{tab:app_regime}
\centering
\small
\begin{tabular}{@{}lcc@{}}
\toprule
Benchmark, replacement & Block MAP $-$ RME & Hard $0.5$ $-$ RME\\
\midrule
  Pong, IND    & $+.0203$ $[.0180,.0245]$ & $+.0206$ $[.0146,.0247]$\\
  Pong, COH    & $+.0275$ $[.0192,.0347]$ & $+.0242$ $[.0220,.0286]$\\
  Voronoi, IND & $+.0215$ $[.0135,.0305]$ & $+.0153$ $[.0109,.0197]$\\
  Voronoi, COH & $+.0250$ $[.0143,.0357]$ & $+.0201$ $[.0139,.0271]$\\
\bottomrule
\end{tabular}
\end{table}

  RME also has lower all-valid error than either control in every paired
  representation: control-minus-RME differences range from $+.0037$ to
  $+.0077$ on Pong and from $+.0053$ to $+.0076$ on Voronoi, with positive
  intervals in every cell. RME's aggregate $R^2$ is $.7255/.7219$ (Pong
  IND/COH) and $.9679/.9623$ (Voronoi IND/COH). With three Pong
  representations, the whole-representation intervals are coarse; the
  per-representation win counts carry the Pong evidence.

\subsection{Recursive errors by number of valid views}
\label{app:res_strata}
Access labels enter only this evaluation. RME and median predictions are
those of Table~\ref{tab:recursive}.

\begin{table}[h]
\caption{Recursive RME versus the memoryless median by number of valid views.
Share of any-hidden factor-frames, factor-macro MSE, and the paired
difference (median minus RME) with 95\% whole-representation intervals.}
\label{tab:app_strata}
\centering\small\setlength{\tabcolsep}{4pt}
\begin{tabular}{@{}llccccc@{}}
\toprule
Benchmark & Valid & Share & Median & RME & Median $-$ RME\\
\midrule
Pong, IND    & 2 & 79.2\% & .2401  & .2655 & $-.0254$ $[-.0329,-.0205]$\\
             & 1 & 19.1\% & .8644  & .3658 & $+.4986$ $[.4403,.6007]$\\
             & 0 & 1.7\%  & 1.3363 & .6247 & $+.7117$ $[.6120,.8361]$\\
Pong, COH    & 2 & 79.2\% & .2408  & .2677 & $-.0269$ $[-.0410,-.0196]$\\
             & 1 & 19.1\% & .8825  & .3984 & $+.4841$ $[.4262,.5971]$\\
             & 0 & 1.7\%  & 1.2618 & .5434 & $+.7183$ $[.6447,.7860]$\\
Voronoi, IND & 2 & 78.4\% & .0124  & .0129 & $-.0005$ $[-.0015,.0002]$\\
             & 1 & 20.0\% & .6641  & .1233 & $+.5409$ $[.5016,.5802]$\\
             & 0 & 1.5\%  & 1.2037 & .5063 & $+.6975$ $[.4255,.8858]$\\
Voronoi, COH & 2 & 78.4\% & .0123  & .0170 & $-.0047$ $[-.0066,-.0028]$\\
             & 1 & 20.0\% & .6294  & .1527 & $+.4767$ $[.4458,.5076]$\\
             & 0 & 1.5\%  & 1.2336 & .5427 & $+.6909$ $[.5483,.8294]$\\
\bottomrule
\end{tabular}
\end{table}

RME wins every representation with one or no valid view. With two valid
views, the median wins every Pong and every Voronoi COH representation;
Voronoi IND is mixed (2/5). The no-valid stratum (52 and 22 factor-blocks per
representation) compares RME with a median of replaced views, not with the
learned dynamics alone.

\subsection{One-step same-evidence controls}
\label{app:res_controls}

\begin{table}[h]
\caption{Same-evidence controls on BISCUIT--Arm-Voronoi, aggregate $R^2$ /
$\EH$ / $\EV$; five systems, one-step updates.}
\label{tab:app_biscuit}
\centering
\small
\begin{tabular}{@{}lcc@{}}
\toprule
Update & IND & COH\\
\midrule
RME update (average regimes) & .9626 / .04239 / .01458 & .9642 / .04054 / .01457\\
Block MAP regime & .9583 / .04844 / .01533 & .9602 / .04602 / .01535\\
Hard validity at 0.5 & .9590 / .04742 / .01514 & .9607 / .04537 / .01514\\
Frame MAP regime & .9510 / .06301 / .01372 & .9548 / .05783 / .01370\\
$\chi^2$ innovation gate, 99\% & .9272 / .09669 / .01994 & .9258 / .09904 / .01988\\
Local Student-$t$, $\nu=4$ & .9458 / .07497 / .01188 & .9420 / .08066 / .01164\\
\bottomrule
\end{tabular}
\end{table}

The BISCUIT controls were specified after the CITRIS comparison had been
run. On BISCUIT, the hard validity rule has higher hidden error than RME by 0.0050
with IND ($[0.0038,0.0062]$) and 0.0048 with COH ($[0.0037,0.0060]$), and
block MAP by 0.0061 ($[0.0046,0.0076]$) and 0.0055 ($[0.0043,0.0067]$); RME
wins all five systems in each case. On CITRIS, the hard rule exceeds RME's
hidden error by 0.0041 and 0.0050 on Pong IND and COH and by 0.0052 and 0.0058
on Voronoi IND and COH, with no seed in which it wins; block MAP exceeds it by 0.0043 and 0.0051 on
Pong and by 0.0083 and 0.0086 on Voronoi. All controls use the calibrated scale
and fixed hyperparameters: a 99\% $\chi^2$ gate with factor-group degrees of
freedom, and five iterations of Student-$t$ reweighting with $\nu=4$.

\subsection{Supervised GRU information budget}
\label{app:res_gru}

\begin{table}[h]
\caption{Supervised GRU on CITRIS--Voronoi, aggregate $R^2$ / $\EH$ / $\EV$;
five systems, $p=0.8$. Diagnostic only; not a matched RME baseline.}
\label{tab:app_gru}
\centering
\small
\begin{tabular}{@{}lcc@{}}
\toprule
Input & IND & COH\\
\midrule
One view & .6911 / .4534 / .0752 & .6793 / .4724 / .0766\\
Three views & .8522 / .2327 / .0214 & .8534 / .2311 / .0210\\
\bottomrule
\end{tabular}
\end{table}

Both GRUs are trained on rendered training trajectories with IND access masks
and causal-state supervision, using the same recipe: 20 epochs, hidden width
64, sequence length 32, learning rate $10^{-3}$. They measure how much
information one or three views carry for a supervised learner; they are not an
information-matched comparison with RME. Three views raise aggregate $R^2$ by
0.161 with IND ($[0.158,0.165]$) and 0.174 with COH ($[0.164,0.184]$), 5/5
systems each. The three-view model has 18{,}308
parameters, the one-view model 15{,}236.

\subsection{Channel dependence and the manipulation check}
\label{app:res_checks}

On every frame where all factors are valid in all views, the three frozen
encodings are identical (176 frames per Pong seed and policy, 212--280 per
Voronoi seed and policy). When the target factor is valid in all views but
other factors may be replaced, pairwise residual correlations average 0.76 on
Pong and 0.65 on Voronoi, and the participation rank of the three-view
residual covariance averages 1.50 and 1.68. These diagnostics use test access
labels only to form strata; they enter neither calibration nor inference.

\begin{table}[h]
\caption{Observed changed $R^2$ against Eq.~\ref{eq:manipulation}.}
\label{tab:app_manipulation}
\centering
\small
\begin{tabular}{@{}lcccc@{}}
\toprule
System, replacement & Effective $p$ & Observed & Prediction & Difference\\
\midrule
CITRIS--Voronoi, IND & 0.8 & .5573 & .5911 & $-.0338$\\
CITRIS--Voronoi, COH & 0.8 & .5952 & .5911 & $+.0041$\\
BISCUIT--Arm-Voronoi, IND & 0.8 & .5344 & .5909 & $-.0565$\\
BISCUIT--Arm-Voronoi, COH & 0.8 & .5927 & .5909 & $+.0018$\\
CaRiNG--NG, hidden target, IND & 0 & $-.8016$ & $-.8021$ & $+.0005$\\
CaRiNG--NG, hidden target, COH & 0 & $-.8046$ & $-.8021$ & $-.0025$\\
\bottomrule
\end{tabular}
\end{table}

COH donors are not independent across frames, so their close agreement
with the formula reflects the per-frame marginal rather than the
independence premise.

\subsection{Reference diagnostics}
\label{app:res_reference}

\begin{table}[h]
\caption{Spearman correlation between the score of the fixed correction
$U_t=M_t^v$ and its realized benefit, $p=0.8$. The aligned reference averages
the two other views; the residual score is $-\|M_t^v-D_t\|_Q^2$. Mean and
sample SD over seeds.}
\label{tab:app_reference}
\centering
\small
\begin{tabular}{@{}llccc@{}}
\toprule
System & Replacement & Aligned & Shuffled & Residual\\
\midrule
CITRIS--Pong & IND & $0.236_{.024}$ & $-0.104_{.008}$ & $0.154_{.037}$\\
CITRIS--Pong & COH & $0.237_{.027}$ & $-0.105_{.002}$ & $0.153_{.036}$\\
CITRIS--Voronoi & IND & $0.417_{.037}$ & $0.019_{.023}$ & $-0.067_{.044}$\\
CITRIS--Voronoi & COH & $0.417_{.039}$ & $-0.001_{.020}$ & $-0.096_{.044}$\\
Known-coordinate SCM & IND & $0.558_{.002}$ & $0.110_{.003}$ & $0.170_{.005}$\\
Known-coordinate SCM & COH & $0.559_{.002}$ & $0.111_{.003}$ & $0.170_{.005}$\\
\bottomrule
\end{tabular}
\end{table}

Figure~\ref{fig:reference_recursive}a stratifies the aligned-minus-shuffled
correlation by the true number of valid scoring references, which is used
only after inference. For Voronoi IND/COH and the SCM IND/COH, the values are
$-0.077/-0.109/-0.142/-0.134$ with no valid reference,
$0.137/0.145/0.202/0.201$ with one, and $0.574/0.602/0.546/0.548$ with two.

\subsection{DMS transfer}
\label{app:res_dms}

\begin{table}[h]
\caption{DMS at $p=0.8$, five seeds, $L=1$: aggregate $R^2$ / $\EH$ / $\EV$
within the partially accessible stream.}
\label{tab:app_dms}
\centering
\small
\begin{tabular}{@{}lcc@{}}
\toprule
Update & Native, one view & Repeated, three views\\
\midrule
Paired full render & .599 / .701 / .701 & .600 / .700 / .701\\
Dynamics only & .572 / .747 / .747 & .572 / .746 / .748\\
Current measurement or view mean & .363 / 2.615 / .714 & .506 / 1.092 / .632\\
Coordinate median & -- & .540 / .948 / .661\\
Fixed precision & .373 / 2.544 / .712 & .507 / 1.088 / .632\\
RME, frame & .582 / .793 / .716 & .594 / .726 / .698\\
Validity-informed & .589 / .747 / .712 & .631 / .665 / .632\\
\bottomrule
\end{tabular}
\end{table}

With one view, RME's hidden error exceeds that of the dynamics prior in all
five seeds\rev{; its aggregate $R^2$ is slightly higher (0.582 against 0.572)
and close to the validity-informed update (0.589), while using the measurement
directly raises hidden error to 2.615}. With three views it falls from 0.746 to 0.726, while all-valid
error rises from 0.632 for mean fusion to 0.698. On an entirely clean
re-rendering the corresponding all-valid errors are 0.7007 and 0.7010.

\subsection{Known-coordinate SCM}
\label{app:res_scm}

\begin{table}[h]
\caption{Update rules in known causal coordinates, $p=0.8$, IND replacement,
five seeds: aggregate $R^2$ / $\EH$ / $\EV$. Both fusion rows include the
dynamics prediction.}
\label{tab:app_scm}
\centering
\small
\begin{tabular}{@{}lc@{}}
\toprule
Update & $R^2$ / $\EH$ / $\EV$\\
\midrule
Dynamics only & .495 / .488 / .493\\
Precision fusion of prior and all views & .747 / .382 / .122\\
Median of views fused with prior & .747 / .317 / .179\\
Smallest-residual view & .604 / .443 / .328\\
Hard elimination & .733 / .361 / .165\\
MAP regime & .771 / .312 / .138\\
RME update, one frame & .791 / .280 / .130\\
RME update, block prefix & .800 / .264 / .128\\
RME update, full block (uses future frames) & .810 / .245 / .127\\
Validity-informed & .843 / .184 / .122\\
\bottomrule
\end{tabular}
\end{table}

With known coordinates and correct scales, the ordering of
Table~\ref{tab:controls} appears without representation learning: averaging
over regimes beats the most probable regime, which beats hard elimination
and residual selection, and block evidence adds to the per-frame update.

\subsection{Causal-factor partition ablation}
\label{app:res_grouping}

In TCO, perceptual access is indexed by causal factor: changing $O_t^k$
changes how $C_t^k$ is exposed to perception without changing the structural
equation that evolves $C_t^k$. A learned CRL factor may occupy multiple latent
coordinates, so RME assigns those coordinates a shared access regime. E51 asks
whether this factor-wise alignment matters after identification.

We rerun recursive RME on the five frozen CITRIS--Voronoi representations
while changing only the partition of latent coordinates into factor groups.
For each representation, eight deterministic non-trivial repartitions preserve
the complete assigned-coordinate pool and the original group-size multiset
while breaking the original within-factor co-membership. Whole-group
permutations are excluded because they only relabel factors. The encoder,
transition, observations, masks, donors, calibration, access prior, block
boundaries, and uncertainty-propagation draws are unchanged.

The eight shuffled results are averaged within each representation before
computing paired differences, so the statistical unit remains the five frozen
representations rather than the forty individual repartitions.

\begin{table}[t]
\caption{\textbf{Breaking causal-factor alignment degrades recursive
maintenance on CITRIS--Voronoi.}
Shuffled values are within-representation means over eight pre-specified
non-trivial repartitions that preserve the assigned coordinate pool and group
sizes. Positive $\Delta E_H$ means that breaking the learned factor alignment
increases hidden-state error.}
\label{tab:app_grouping}
\centering
\small
\setlength{\tabcolsep}{4pt}
\begin{tabular}{@{}lccccc@{}}
\toprule
& \multicolumn{3}{c}{Any-hidden error $E_H$}
& \multicolumn{2}{c}{All-valid error $E_V$}\\
\cmidrule(lr){2-4}\cmidrule(lr){5-6}
Replacement &
Learned &
Shuffled &
$\Delta E_H$ [95\% CI] &
Learned &
Shuffled\\
\midrule
IND &
.04240 &
.06086 &
$+.01846$ $[.01621,.02070]$ &
.01165 &
.01320\\
COH &
.05139 &
.07281 &
$+.02142$ $[.01845,.02390]$ &
.01244 &
.01364\\
\bottomrule
\end{tabular}
\end{table}

The learned causal-factor partition has lower hidden-state error than the mean
matched repartition in all five representations under both replacement
mechanisms. Relative to the shuffled-partition mean, it lowers $E_H$ by
30.3\% under IND and 29.4\% under COH. The $E_V$ comparison has the same 5/5
ordering, so this gain is not obtained by sacrificing all-valid frames relative
to the matched partition control.
The same ordering holds when only one of the three views remains valid, the
common regime in which valid evidence is a minority: $E_H$ is $.1233$ versus
$.1589$ under IND and $.1527$ versus $.1876$ under COH, with the learned
partition winning all five representations in both cases. The zero-valid
stratum is sparse and is not used for the primary claim.
This is a post-identification structural ablation, not a causal-discovery test.
It shows that causal-state maintenance benefits from aligning factor-wise
access with the factorization supplied by the frozen CRL model; it does not
establish that this factorization is unique or recoverable from arbitrary
observations. \rev{Appendix~\ref{app:reb_grouping} adds groupings learned from
observational dependence and a single shared regime, and extends the
comparison to Pong.}

\section{Preliminary executions}
\label{app:earlier}

Preliminary executions used the fixed scale $r=0.49$ and point-estimate
feedback. Their RME results are superseded by the paired comparisons of
Tables~\ref{tab:recursive}--\ref{tab:anchored} and are not used for any
claim. Four exhibits come from these executions because they do not involve
the measurement scale: the recovery measurements of Table~\ref{tab:access}A
and the retraining row of Table~\ref{tab:access}B, the reference diagnostics
(Figure~\ref{fig:reference_recursive}a and Appendix~\ref{app:res_reference}),
the DMS results (Appendix~\ref{app:res_dms}), and the known-coordinate SCM
(Appendix~\ref{app:res_scm}). One preliminary result supports the
Discussion: on BISCUIT, an RME update that used full-block evidence with block
boundaries shifted by half a block performed worse than the per-frame update
despite seeing future frames (hidden error 0.067 against 0.053).

\section{Reproducibility and provenance}
\label{app:reproducibility}

The confirmatory paired experiments underlying
Tables~\ref{tab:recursive}--\ref{tab:anchored} were specified before
execution. Each run records hashes of its source and configuration at start
and end, aborts if either changes, and archives the executed source,
checkpoint hashes, calibration indices, random seeds, and raw predictions.
Within a representation, compared conditions use the same frozen checkpoint,
cached encodings, transition, masks, donors, and, where applicable, matched
Monte Carlo draws. Tree-based transitions can amplify small
hardware-dependent differences between encodings, so paired comparisons are
computed from a shared cache rather than from independently regenerated
inputs.

The valid-view analysis in Appendix~\ref{app:res_strata} is a post-hoc
descriptive evaluation of archived predictions rather than a new inference
experiment. Its stratification protocol was fixed before inspecting
stratum-specific errors, and true access labels are used only for evaluation.
The causal-factor partition ablation in Appendix~\ref{app:res_grouping} was
registered before E51 inference. For each CITRIS--Voronoi representation, all
eight deterministic, non-trivial, size-matched repartitions and the
within-representation aggregation rule were fixed in advance. The
learned-partition condition reproduces the corresponding E50 recursive RME
latent predictions exactly (maximum absolute difference zero). No test causal
state or true access label is available to inference in either experiment.

\rev{The tests of Appendix~\ref{app:rebuttal} were specified before execution
and run in the same harness, which reproduces the archived recursive
predictions of Table~\ref{tab:recursive} exactly (maximum absolute difference
zero). Every quantity they estimate, such as the common-error fraction, the
pixel-noise level, the donor neighbourhood size, the detectors, and the
data-driven groupings, is estimated on training data only, and test access
labels enter only evaluation and stratification. The analysis of the access
prior in Appendix~\ref{app:reb_zero} is a post-hoc descriptive evaluation of
archived runs.}

The supplement contains experiment configurations, executed-source snapshots,
per-representation summaries, aggregation scripts, and unit tests covering
the regime likelihood, mixture variance, recursive uncertainty propagation,
one-step and recursive controls, causal-factor repartition checks, and
information-access constraints. These checks include that future measurements
cannot change past estimates, access labels reach only evaluation or the
explicit validity-informed control, shuffled factor partitions preserve the
assigned-coordinate pool and group-size multiset, and the learned-partition
E51 condition reproduces E50. Training datasets and checkpoint binaries are
regenerated from the official generators and training scripts described in
Appendix~\ref{app:benchmarks}. Table~\ref{tab:app_map} maps each reported
exhibit to the supplement experiment or analysis that produces it.

\begin{table}[h]
\caption{Reported exhibits and the supplement experiments or analyses that
produce them.}
\label{tab:app_map}
\centering
\small
\setlength{\tabcolsep}{4pt}
\begin{tabular}{@{}p{0.47\linewidth}p{0.47\linewidth}@{}}
\toprule
Exhibit & Source experiment / analysis\\
\midrule

Table~\ref{tab:recursive},
Table~\ref{tab:app_regime}
&
\texttt{e50\_\{pong,voronoi\}\_corrected\_recursive\_controls}
\\

Table~\ref{tab:anchored}B,
Figure~\ref{fig:reference_recursive}b,
Table~\ref{tab:app_recursive}
&
\texttt{e43t\_\{pong,voronoi\}\_recursive\_uncertainty}
\\

Table~\ref{tab:controls} (CITRIS)
&
\texttt{e44\_\{pong,voronoi\}\_matched\_controls}
\\

Table~\ref{tab:controls} (BISCUIT),
Table~\ref{tab:app_biscuit}
&
\texttt{e47\_biscuit\_matched\_controls}
\\

Table~\ref{tab:anchored}A,
Table~\ref{tab:app_anchored}
&
\texttt{e42s\_\{pong,voronoi\}\_paired\_calibration}
\\

Table~\ref{tab:app_strata}
&
\texttt{e49\_valid\_view\_strata}
(post-hoc descriptive analysis of archived predictions)
\\

Table~\ref{tab:app_grouping}
&
\texttt{e51\_voronoi\_causal\_grouping\_ablation}
\\

Table~\ref{tab:app_gru}
&
\texttt{e46\_voronoi\_fair\_gru}
\\

Table~\ref{tab:app_manipulation},
channel-dependence diagnostics
&
\texttt{e45\_replacement\_r2\_sanity}
\\

Table~\ref{tab:access}A,
Figure~\ref{fig:reference_recursive}a,
Tables~\ref{tab:app_reference}--\ref{tab:app_scm}
&
Preliminary executions described in Appendix~\ref{app:earlier}
\\

\rev{Table~\ref{tab:robustness}}
&
\rev{\texttt{e52}, \texttt{e56}, \texttt{e59}, \texttt{e60}}
\\

\rev{Appendix~\ref{app:reb_filters}}
&
\rev{\texttt{e53} (recursive robust filters)}
\\

\rev{Appendix~\ref{app:reb_boundaries}}
&
\rev{\texttt{e52} (block boundaries and access prior)}
\\

\rev{Appendix~\ref{app:reb_correlation}}
&
\rev{\texttt{e56} (view correlation and independent pixel noise)}
\\

\rev{Appendix~\ref{app:reb_init}}
&
\rev{\texttt{e54} (initialization)}
\\

\rev{Appendix~\ref{app:reb_single}}
&
\rev{\texttt{e57} (single view)}
\\

\rev{Appendix~\ref{app:reb_donor}}
&
\rev{\texttt{e59} (detectability and conditional donors)}
\\

\rev{Appendix~\ref{app:reb_loss}}
&
\rev{\texttt{e60} (joint and sustained loss of access)}
\\

\rev{Appendix~\ref{app:reb_zero}}
&
\rev{\texttt{e55}; post-hoc analysis of archived \texttt{e50} and \texttt{e52} runs}
\\

\rev{Appendix~\ref{app:reb_grouping}}
&
\rev{\texttt{e58} (data-driven groupings)}
\\

\rev{Appendix~\ref{app:reb_scm}}
&
\rev{\texttt{e61} (known-coordinate recursion)}
\\

\bottomrule
\end{tabular}
\end{table}

\begingroup\revcolor
\FloatBarrier
\renewcommand{\topfraction}{0.95}\renewcommand{\bottomfraction}{0.6}%
\renewcommand{\textfraction}{0.05}\renewcommand{\floatpagefraction}{0.85}%
\setcounter{topnumber}{3}\setcounter{bottomnumber}{2}\setcounter{totalnumber}{5}%
\section{Relaxing the protocol: additional tests}
\label{app:rebuttal}

This appendix relaxes the assumptions of the main protocol one at a time. Each
test was specified before running and uses the frozen encoders, transitions,
calibration, and harness of the main experiments; unless a test changes them on
purpose, it also uses the same encodings, masks, donors, and Monte Carlo draws.
Whole representations are the statistical unit (three for Pong, five for
Voronoi), with paired percentile 95\% intervals from 20{,}000 resamples and
win counts per representation. No test causal state or access label enters
inference, calibration, or any selection step. Table~\ref{tab:robustness}
summarizes the Voronoi results. Below, ``original'' masks and donors are those
of the main experiments.

\FloatBarrier
\subsection{Robust filters under recursion}
\label{app:reb_filters}

The $\chi^2$ gate and the Student-$t$ update of Table~\ref{tab:controls} now
run recursively. Each feeds back its own mean and analytical variance through
the frozen transition with the same 64 Monte Carlo draws as RME, and keeps the
one-step hyperparameters: a 99\% gate with factor-group degrees of freedom, and
$\nu=4$ with five reweighting iterations. The gate tests each view on its own
innovation $M_t^v-D_t$ with variance $q_t+r$, fuses the retained views with the
prediction, and keeps $(D_t,q_t)$ when no view is retained.

\begin{table}[h]
\revcolor
\caption{Recursive hidden-state error $\EH$ of robust filters; means over three
Pong and five Voronoi representations; lower is better. The RME row is that of
Table~\ref{tab:recursive}.}
\label{tab:reb_filters}
\centering
\small
\begin{tabular}{@{}lccc@{}}
\toprule
Benchmark, replacement & RME & $\chi^2$ gate, 99\% & Student-$t$, $\nu=4$\\
\midrule
Pong, IND    & .290 & .433 & .349\\
Pong, COH    & .297 & .426 & .379\\
Voronoi, IND & .042 & .192 & .148\\
Voronoi, COH & .051 & .221 & .184\\
\bottomrule
\end{tabular}
\end{table}

RME has lower hidden error than both filters in every representation; on
average its error is 30--78\% lower than the gate's and 17--72\% lower than that
of the Student-$t$ update. Recursion widens the gap. On Pong with IND
replacement, the gate's excess over RME grows from 0.034 in one-step updates
(Table~\ref{tab:controls}) to 0.142, because the gate locks out: once its
prediction drifts, it keeps rejecting valid views. Under the original masks it
rejects every view although at least two are valid in 7\% of factor-frames on
Pong and 2\% on Voronoi, and its longest run of fully rejected frames reaches
17--18 frames on Pong, against access blocks of 4 frames. In the joint-loss test
of Appendix~\ref{app:reb_loss} (8-frame blocks), in the first two frames after
access returns, the gate rejects a valid view in 31\% of frames on Pong and 8\%
on Voronoi, against 6\% and 0.3\% for RME. The Student-$t$ update has slightly
lower all-valid error on Pong (0.244 against 0.253); on Voronoi RME is lower on
both measures.\rebuttalcite{E53_filters.tex}{ Table~\ref{tab:reb_filters_full}
gives the paired differences.}

\FloatBarrier
\subsection{Block boundaries and the nominal access probability}
\label{app:reb_boundaries}

Known boundaries are removed in two ways. Shifted boundaries reset the regime
weights $\delta\in\{1,2,3\}$ frames after each true block start. A constant
hazard replaces the reset: at every frame, the access regime of each view is
redrawn from its prior with probability $h$,
\begin{equation*}
w_t(s)\propto\ell_t(s)\sum_{s'}T(s\mid s')\,w_{t-1}(s'),\qquad
T(s\mid s')=\prod_v\Bigl[(1-h)\,\mathbf{1}[s_v=s'_v]+h\,\pi_v(s_v)\Bigr].
\end{equation*}
The block reset of Section~\ref{sec:rme} is the special case $h=1$ at known
block starts and $h=0$ elsewhere. We use $h=1/L=0.25$ from the nominal block
length, without tuning. A redraw can keep the same regime, so this is not a
switch every four frames. No realized boundary or access label enters
inference.

\begin{table}[h]
\revcolor
\caption{Recursive RME hidden-state error $\EH$ with and without known block
boundaries; means over representations. Median fusion is memoryless and uses
no boundaries.}
\label{tab:reb_boundaries}
\centering
\small
\begin{tabular}{@{}lcccc@{}}
\toprule
Benchmark, replacement & Known & Constant hazard 0.25 & Shifted by 2 frames & Median fusion\\
\midrule
Pong, IND    & .2901 & .2939 & .3092 & .3770\\
Pong, COH    & .2972 & .3072 & .3260 & .3797\\
Voronoi, IND & .0424 & .0536 & .0749 & .1615\\
Voronoi, COH & .0514 & .0621 & .0853 & .1540\\
\bottomrule
\end{tabular}
\end{table}

\begin{table}[h]
\revcolor
\caption{Without boundary input (constant hazard 0.25): hidden-state error of
hard validity minus that of RME, with paired 95\% intervals and the number of
representations in which RME is lower.}
\label{tab:reb_boundaries_diff}
\centering
\small
\begin{tabular}{@{}lcc@{}}
\toprule
Benchmark, replacement & Hard $-$ RME [95\% CI] & RME wins\\
\midrule
Pong, IND    & $+.021$ $[.016,.026]$ & 3/3\\
Pong, COH    & $+.021$ $[.011,.031]$ & 3/3\\
Voronoi, IND & $+.017$ $[.014,.021]$ & 5/5\\
Voronoi, COH & $+.027$ $[.019,.036]$ & 5/5\\
\bottomrule
\end{tabular}
\end{table}

Without boundaries, RME's hidden error rises by 1--3\% on Pong and 21--26\% on
Voronoi and stays 19--67\% below median fusion
(Table~\ref{tab:reb_boundaries}); RME keeps lower hidden error than hard
validity in every representation (Table~\ref{tab:reb_boundaries_diff}). With
any shift, even by one frame, RME's hidden error is higher than with no boundary
input, either $L=1$ or the hazard, in all four settings, and every shift raises
it relative to known boundaries in every
representation\rebuttalcite{E52_boundaries.tex}{
(Tables~\ref{tab:reb_boundaries_full} and~\ref{tab:reb_boundaries_paired})}.
Unless boundaries are exact, the constant hazard is the safer choice. The hazard
was not tuned: with $h=0.50$ RME's hidden error changes by less than 3\%, and
with $h=0.10$ it rises by 1--2\% on Pong and 14\% on Voronoi.

\paragraph{Nominal access probability.}
The assumed $p$ took the values 0.6, 0.7, 0.8, 0.9, and 0.95 while the true $p$
stayed at 0.8, with known boundaries and with the constant hazard. Relative to
$p=0.8$, mean RME hidden error changes by at most 1.6\% on Pong and 4.0\% on
Voronoi with known boundaries, and by at most 1.0\% and 7.5\% with the hazard;
the largest change is Voronoi with COH replacement, the hazard, and $p=0.95$
(0.0621 to 0.0667). RME has lower hidden error than hard validity in every
representation at every $p$, in both boundary conditions. The reported method
keeps $p=0.8$; the sweep was not used to select
$p$.\rebuttalcite{E52_access_prior.tex}{ Table~\ref{tab:reb_prior_full} lists
all values with $\EV$ and paired differences.}

\FloatBarrier
\subsection{View correlation and independent pixel noise}
\label{app:reb_correlation}

\paragraph{Common-error channel.}
Valid views may share one error term: $M_t^v=Z_t+c_t+e_t^v$ with
$\operatorname{Var}(c_t)=\rho r$ and $\operatorname{Var}(e_t^v)=(1-\rho)r$. A
single view keeps variance $r$, and the valid block of the likelihood has
covariance $(1-\rho)r\,I+(q_t+\rho r)\mathbf{1}\mathbf{1}^\top$, still
diagonal plus rank one, so three agreeing views no longer count as three
independent measurements. RME, Block MAP, and hard validity use the same
channel. We run uniform $\rho\in\{0,0.25,0.5,0.75,0.9\}$ and a per-coordinate
estimate $\hat\rho_j=\operatorname{clip}(1-\hat r_{e,j}/r_j,0,0.99)$, where
$\hat r_{e,j}$ is half the mean squared difference between two valid views on
rendered training frames with fresh mask and donor seeds; no test data enter
the estimate. On Voronoi with $\hat\rho$, RME has hidden error 0.0427 against
0.0607 for Block MAP and 0.0576 for hard validity under IND replacement (5/5),
and 0.0501 against 0.0724 and 0.0677 under COH. On Pong the training estimate
did not meet the pre-specified eligibility rule, so only the uniform sweep is
reported there. Across the sweep, both hard rules have higher hidden error than
RME at every $\rho$, in every representation and for both replacements, on
both benchmarks, in recursive and in one-step updates.

\paragraph{Independent pixel noise.}
View-specific Gaussian pixel noise is added after rendering; trajectories,
masks, and donors are unchanged. Before any test run, the noise level is chosen
per representation on held-out training frames, from a fixed grid of standard
deviations, as the level whose drop in full-observation probe $R^2$ is closest
to 0.03 (N2; N1 targets 0.01), and $r$ is recalibrated on noisy training frames
with the procedure of Appendix~\ref{app:calibration}. On Pong the achieved drop
is 0.012--0.032. On Voronoi even the largest level of the grid lowers $R^2$ by
only 0.003--0.006, so N1 and N2 coincide, and one representation selected zero
noise; it remains in the averages. The noise lowers the mean cross-view residual
correlation of Appendix~\ref{app:res_checks} only from 0.76 to 0.69 on Pong and
does not lower it on Voronoi (0.65 to 0.67). This test therefore checks
robustness to added independent noise, not to independent latent errors. With
the independent channel and IND replacement at N2, RME has hidden error 0.326
on Pong against 0.373 for Block MAP and 0.382 for hard validity, and 0.046 on
Voronoi against 0.070 and 0.062; COH gives the same
ordering.\rebuttalcite{E56_correlation.tex}{
Table~\ref{tab:reb_correlation_full} lists every condition.}

\FloatBarrier
\subsection{Initialization}
\label{app:reb_init}

The recursion restarts every 100 frames. At each restart it starts from the
clean encoding of the restart frame with $P_0=r$, as in the main protocol; from
that encoding plus Gaussian noise with standard deviation $\kappa\sigma_0$,
$\kappa\in\{0.5,1\}$; from the training prior mean with the prior variance; or
from the prior updated with the three, possibly replaced, views alone. After 16
frames, the hidden error of the prior-mean restart differs from that of the
clean restart by at most 0.0002 on Pong and by less than 0.00001 on Voronoi, and
all paired intervals include zero. Averaged over all frames, including those
right after each restart, RME has lower hidden error than Block MAP and hard
validity in every representation under every
initialization\rebuttalcite{E54_initialization.tex}{
(Table~\ref{tab:reb_init_full})}. The result concerns restarts within an
episode, not arbitrary initial states.

\FloatBarrier
\subsection{A single view}
\label{app:reb_single}

Each view is run alone, with its own mask and donors, and the three
single-view results are averaged within a representation. In the one-step
protocol, the prediction from the clean previous encoding is also reported on
its own (dynamics only); it never updates. With one view, a replaced frame
carries no information about the state, so on hidden frames the prediction is
the best available estimate; the question is how much a rule gains on valid
frames for what it loses on hidden ones.

\begin{table}[h]
\revcolor
\caption{One view on CITRIS, one-step updates from the clean previous encoding:
aggregate $R^2$ and hidden-state error $\EH$ of the dynamics prediction and of
one-view RME; means over representations.}
\label{tab:reb_single}
\centering
\small
\begin{tabular}{@{}lcccc@{}}
\toprule
Benchmark, replacement & Dynamics $R^2$ & One-view RME $R^2$ & Dynamics $\EH$ & One-view RME $\EH$\\
\midrule
Pong, IND    & .6463 & .7137 & .3490 & .3819\\
Pong, COH    & .6463 & .7125 & .3490 & .3883\\
Voronoi, IND & .7358 & .9053 & .2216 & .2982\\
Voronoi, COH & .7358 & .9052 & .2216 & .2992\\
\bottomrule
\end{tabular}
\end{table}

One view raises aggregate $R^2$ above the dynamics prediction in every
representation: the paired gains are $+0.067$ $[0.064,0.072]$ and $+0.066$
$[0.063,0.070]$ on Pong (IND and COH, 3/3) and $+0.170$ $[0.162,0.176]$ and
$+0.169$ $[0.161,0.177]$ on Voronoi (5/5). The gain comes from valid frames. On
hidden frames one-view RME stays above the prediction: a rule that cannot see
which frames are hidden cannot accept every real change and reject every donor
(Appendix~\ref{app:gate}). With three views, 78--79\% of hidden frames keep two
valid views, and one-step RME reaches $\EH$ 0.257 on Pong and 0.033 on Voronoi
(Table~\ref{tab:controls}). Under recursion from one clean start, one-view
aggregate $R^2$ is 0.575 and 0.536 on Pong and 0.784 and 0.731 on Voronoi (IND
and COH), against 0.726, 0.722, 0.968, and 0.962 with three views. DMS shows the
same one-view pattern (Appendix~\ref{app:res_dms}).\rebuttalcite{E57_single_view.tex}{
Table~\ref{tab:reb_single_full} compares all one-view update rules.}

\FloatBarrier
\subsection{Donor detectability and conditional donors}
\label{app:reb_donor}

\paragraph{Original donors.}
Per-factor detectors are trained to tell replaced from valid frames using one
view, on rendered training trajectories with simulated masks ($p=0.8$, seeds
disjoint from test): logistic regression and gradient boosting on the frozen
encoding, and a small convolutional network on pixels. Selection uses a
training-side validation split only.

\paragraph{Conditional donors.}
For factor $k$ at test frame $t$, the donor is drawn from training states whose
other factors are close to the current ones: $C_t^{-k}$ is standardized with
training moments, the $K$ nearest states in a pool of at least 100{,}000
training states are found, and the $C^k$ of one of them, chosen uniformly, is
rendered. $K$ is chosen from $\{10,25,50\}$ by a training-only balance test, a
classifier that tries to separate $(C^k,C^{-k})$ from $(\tilde C^k,C^{-k})$;
$K=10$ passes it in all five representations. This approximates the law
$P(C^k\mid C^{-k})$ of Proposition~\ref{prop:frame}; it is not an exact match.
Test sequences keep the causal trajectory and masks, with separate donors per
view, and the detectors are retrained on renders with conditional donors.

\begin{table}[h]
\revcolor
\caption{CITRIS--Voronoi, IND replacement, original masks: single-frame
detection AUROC (macro over factors) and recursive hidden-state error. RME has
lower $\EH$ than hard validity in 5/5 representations in both rows.}
\label{tab:reb_donor}
\centering
\small
\setlength{\tabcolsep}{4pt}
\begin{tabular}{@{}lccccc@{}}
\toprule
& \multicolumn{3}{c}{Detection AUROC} & \multicolumn{2}{c}{Recursive $\EH$}\\
\cmidrule(lr){2-4}\cmidrule(lr){5-6}
Donor & Logistic & Gradient boosting & CNN & RME & Hard validity\\
\midrule
Original empirical pool & .548 & .620 & .595 & .0424 & .0577\\
Approximately conditional ($K=10$) & .499 & .502 & .494 & .0473 & .0716\\
\bottomrule
\end{tabular}
\end{table}

With conditional donors the detectors are near chance, and recursive RME keeps
its advantage: its hidden error is 34\% lower than that of hard validity,
against 26\% with the original donors. Replacing one factor at a time gives
$\EH$ 0.0477 for RME, 0.0617 for hard validity, and 0.0634 for Block MAP (5/5).

\paragraph{Eq.~\ref{eq:manipulation} and retraining.}
Eq.~\ref{eq:manipulation} assumes a donor independent of the target. A
conditional donor is correlated with the target through the other factors. If
the probe residual on a replaced frame is uncorrelated with the replaced
target, then to first order
\begin{equation*}
R^2_{\mathrm{changed}}\approx\Rfull\bigl[(2p-1)+2(1-p)\,R^2_{k\mid-k}\bigr],
\qquad
R^2_{k\mid-k}=\operatorname{Var}\bigl(\mathbb{E}[C^k\mid C^{-k}]\bigr),
\end{equation*}
which reduces to Eq.~\ref{eq:manipulation} when
$R^2_{k\mid-k}=0$. With conditional donors the observed $R^2$ lies 0.01--0.06
above this first-order value in every representation (0.643--0.669 against
0.593--0.631, means over factors; Eq.~\ref{eq:manipulation} gives
0.589--0.593). The exact split of the change puts the difference in the
cross-moment term; the second-moment term stays within $\pm0.012$. On replaced
frames the probe output therefore remains more correlated with the true value
than the out-of-fold estimate of $R^2_{k\mid-k}$ implies, and we use the
first-order formula as an approximation, not as a test of the donor
law\rebuttalcite{E59_eq4.tex}{ (Table~\ref{tab:reb_eq4})}. The same quantity
gives a reference point for retraining: a per-frame pipeline that
detected every replacement and returned $\mathbb{E}[C^k\mid C^{-k}]$ on
replaced frames would reach about
$p\,\Rfull+(1-p)R^2_{k\mid-k}\ge p\,\Rfull\approx0.79$. Access-matched
retraining reaches 0.548 (IND) and 0.585 (COH; Table~\ref{tab:access}B), below
the 0.591 of Eq.~\ref{eq:manipulation}: it does not close the gap, although the
original donors are weakly detectable.

\FloatBarrier
\subsection{Joint and sustained loss of access}
\label{app:reb_loss}

Masks keep the marginal access probability $p=0.8$ per view and factor but
couple the views: for each factor and block, a common Bernoulli($p$) outcome is
drawn, and each view copies it with probability $\rho_m\in\{0,0.5,1\}$ and
otherwise draws its own. Blocks last 4, 8, or 16 frames. Hidden views receive
separate donors or one shared donor per factor-frame. Test sequences are
re-rendered with the same causal trajectories; models and calibration are
unchanged, and RME uses the true block length.

With separate donors, RME keeps lower hidden error than hard validity: with
$\rho_m=0.5$ on Voronoi, 0.1016 against 0.1274 with 8-frame blocks and 0.0747
against 0.0945 with 16-frame blocks (5/5; Table~\ref{tab:robustness}). With a
shared donor, hidden views show the same wrong value, and their agreement
misleads RME. On Voronoi a $\chi^2$ gate is then better, 0.313 against 0.341
for RME with $\rho_m=0.5$ and 0.908 against 1.332 with $\rho_m=1$. With
$\rho_m=1$ the gate is best on Pong as well, and both hard rules match or beat
RME there (within 0.002 with IND replacement, lower by 0.017 with COH). When
access returns, RME recovers quickly: on Voronoi its error over the first two
frames is 0.012, against 0.298 for the gate (8-frame
blocks)\rebuttalcite{E60_joint_loss.tex}{; Table~\ref{tab:reb_loss_full} lists
every condition and rule}.

\FloatBarrier
\subsection{Frames without a valid view, and calibration}
\label{app:reb_zero}

\paragraph{No valid view.}
On factor-frames of the original masks where no view is valid, updating is
worse than keeping RME's own prediction $D_t$: the mean squared error rises by
0.084 and 0.061 on Pong and by 0.143 and 0.162 on Voronoi (IND and COH). The
independent access prior gives this pattern $(1-0.8)^3=0.8\%$ prior mass, and
on these frames RME's median posterior weight on it is 0.08 and 0.01 on Pong
and 0.16 and 0.09 on Voronoi, below 0.5 in every representation. To check the
role of the prior, we reuse the runs of Appendix~\ref{app:reb_boundaries} with
other assumed values of $p$ (Table~\ref{tab:reb_zero}).

\begin{table}[h]
\revcolor
\caption{Increase in mean squared error from updating, relative to keeping
RME's own prediction, on frames with no valid view, for three assumed values
of $p$ (true $p=0.8$); prior mass on the all-invalid pattern in parentheses.
Positive values mean that the update hurts.}
\label{tab:reb_zero}
\centering
\small
\begin{tabular}{@{}lccc@{}}
\toprule
Benchmark, replacement & $p=0.6$ (6.4\%) & $p=0.8$ (0.8\%) & $p=0.95$ (0.0125\%)\\
\midrule
Pong, IND    & $+.0662$ & $+.0840$ & $+.1090$\\
Pong, COH    & $+.0381$ & $+.0607$ & $+.0892$\\
Voronoi, IND & $+.1034$ & $+.1431$ & $+.2065$\\
Voronoi, COH & $+.1248$ & $+.1620$ & $+.2048$\\
\bottomrule
\end{tabular}
\end{table}

The harm grows monotonically through $p=0.6$, 0.7, 0.8, 0.9, and 0.95 in all
four settings as the prior mass on the all-invalid pattern falls from 6.4\% to
0.0125\%, and it is not concentrated at the start of a hidden block. The rare
all-invalid prior thus contributes to the failure, but a larger prior does not
remove it; with the constant hazard the harm also grows with $p$ in all four
settings. Changing $p$ also changes the rest of the prior, so this analysis
supports a contribution of the prior without isolating a unique cause; the
reported method keeps $p=0.8$. A prior that allows correlated loss of access,
and an explicit regime for shared replacements, are natural
extensions.\rebuttalcite{E55_zero_valid.tex}{ Table~\ref{tab:reb_zero_full}
gives all five values of $p$ with intervals. On these frames every update rule
is harmed: RME less than Block MAP in all four settings, and less than hard
validity on Pong but more on Voronoi. With one valid view, RME gains the most.}

\paragraph{Calibration.}
The propagated variance tracks short-term error but not its slow growth over
long horizons (Appendix~\ref{app:res_recursive}), so improved state estimates
should not be read as calibrated long-horizon
uncertainty.\rebuttalcite{E55_calibration.tex}{ Table~\ref{tab:reb_calibration}
reports, by sequence age and against the full-observation encoding as a proxy
target, the 95\% coverage of $\hat Z_t\pm1.96P_t^{1/2}$, the Gaussian negative
log-likelihood, and the ratio of squared error to predicted variance. On Pong
this ratio rises from 0.3--0.5 in the first 8 frames to 3--4 after 512 frames,
while the coverage of the median coordinate stays at 0.94--0.97, so a few large
errors dominate the squared error. On Voronoi the ratio stays between 0.2 and
1.1, and for the prediction itself between 0.3 and 1.4 on both benchmarks.} The
marginal validity posterior still ranks access well (macro AUROC 0.91--0.996;
Appendix~\ref{app:res_anchored}); under recursion its expected calibration
error is 0.007--0.010 on Voronoi and 0.07--0.08 on Pong.

\FloatBarrier
\subsection{Data-driven groupings}
\label{app:reb_grouping}

Appendix~\ref{app:res_grouping} compares the learned causal partition with
size-matched repartitions on Voronoi. Here we add groupings learned from
observational dependence on training encodings, without access labels, and
extend the comparison to Pong. MI grouping clusters coordinates
agglomeratively, with average linkage, on the distance
$1-\mathrm{NMI}(z_i,z_j)$, where $\mathrm{NMI}=I/\sqrt{H_iH_j}$ is computed
from 16 equal-frequency bins per coordinate on 20{,}000 training frames; the
number of groups equals that of the learned partition. MI on increments applies
the same procedure to $z_t-z_{t-1}$. One shared regime puts all coordinates in a
single group. Shuffled partitions follow Appendix~\ref{app:res_grouping}: eight
size-matched repartitions per representation, averaged within the
representation. Only the partition changes; observations, transition,
calibration, prior, boundaries, and draws are those of
Table~\ref{tab:recursive}.

\begin{table}[h]
\revcolor
\caption{Recursive hidden-state error $\EH$ for different partitions of the
latent coordinates into access groups: the learned causal partition, MI
grouping of the encodings and of their increments, one regime shared by all
coordinates, and the mean of eight size-matched shuffles. Means over three Pong
and five Voronoi representations; lower is better.}
\label{tab:reb_grouping}
\centering
\small
\setlength{\tabcolsep}{4pt}
\begin{tabular}{@{}lccccc@{}}
\toprule
Benchmark, replacement & Learned causal & MI & MI of increments & One regime & Shuffles (8)\\
\midrule
Pong, IND    & .29013 & .28679 & .30228 & .42943 & .30044\\
Pong, COH    & .29721 & .29874 & .31820 & .44160 & .31097\\
Voronoi, IND & .04240 & .04537 & .05045 & .17320 & .06086\\
Voronoi, COH & .05139 & .05589 & .05934 & .18588 & .07281\\
\bottomrule
\end{tabular}
\end{table}

The learned partition has the lowest mean hidden error in every setting except
Pong with IND replacement, where MI grouping is 1\% lower. MI grouping comes
closest: the learned partition's error is within about 1\% of it on Pong and
6--8\% lower on Voronoi. Against the other alternatives its error is lower in
every setting: by 4--16\% against MI on increments, 32--76\% against one shared
regime, and 3--4\% on Pong and about 30\% on Voronoi against the shuffles.

\begin{table}[h]
\revcolor
\caption{Mean over representations of the hidden-state error of each of the
eight size-matched shuffles minus that of the learned partition.}
\label{tab:reb_grouping_shuffles}
\centering
\small
\setlength{\tabcolsep}{3.5pt}
\begin{tabular}{@{}lcccccccc@{}}
\toprule
Benchmark, replacement & S0 & S1 & S2 & S3 & S4 & S5 & S6 & S7\\
\midrule
Pong, IND    & .00648 & .00634 & .00692 & .01439 & .01771 & .00644 & .00949 & .01471\\
Pong, COH    & .01259 & .01092 & .01282 & .01663 & .01851 & .01163 & .01147 & .01548\\
Voronoi, IND & .02319 & .01679 & .01584 & .02318 & .02029 & .01481 & .01616 & .01738\\
Voronoi, COH & .02975 & .01948 & .01988 & .02937 & .02041 & .01470 & .01640 & .02141\\
\bottomrule
\end{tabular}
\end{table}

\FloatBarrier
\subsection{Known coordinates with true scales}
\label{app:reb_scm}

The known-coordinate SCM of Appendix~\ref{app:benchmarks} (seeds 542--546) is
run recursively with the true transition, $r=0.49$, and $q_{\mathrm{res}}=0.49$,
so no scale is fitted. RME's advantage therefore cannot come from a fitted
scale.

\begin{table}[h]
\revcolor
\caption{Known-coordinate SCM, recursive maintenance with the true transition
and noise scales: hidden-state error $\EH$, five simulation seeds; lower is
better.}
\label{tab:reb_scm}
\centering
\small
\begin{tabular}{@{}lcccc@{}}
\toprule
Replacement & RME & Hard validity & Block MAP & Student-$t$\\
\midrule
IND & .318 & .348 & .359 & .376\\
COH & .341 & .375 & .391 & .384\\
\bottomrule
\end{tabular}
\end{table}

RME has the lowest hidden error under both replacements
(Table~\ref{tab:reb_scm}). Run with the same code, recursion widens its
advantage: with IND replacement, the gap to Block MAP grows from 0.027
$[0.025,0.028]$ in one-step updates to 0.041 $[0.037,0.046]$, and the gap to hard
validity from 0.020 to 0.030; with COH replacement, from 0.026 to 0.050 and from
0.019 to 0.034 (5/5 seeds throughout). Recursion thus amplifies the cost of
committing to one regime in known coordinates as well, but 1.5- to 1.9-fold
rather than three- to fivefold as on CITRIS. The one-step values of this harness
differ slightly from Table~\ref{tab:app_scm}, which used the earlier evaluation
code\rebuttalcite{E61_scm.tex}{; Table~\ref{tab:reb_scm_full} lists every update
rule}.

\FloatBarrier
\subsection{Full results}
\label{app:reb_full}

The tables below list every condition of the tests in this appendix. They are
exported by script from the archived per-unit results, with no number typed by
hand. Unless stated otherwise, values are means over representations, intervals
are paired percentile 95\% intervals over whole representations (20{,}000
resamples), and $n_+$ is the number of representations with a positive
difference.

\rebuttaltable{E53_filters.tex}{Recursive robust filters: paired differences in
$\EH$ and $\EV$ against RME, with 95\% intervals and win counts.}{tab:reb_filters_full}
\rebuttaltable{E52_boundaries.tex}{Block boundaries, recursive $\EH$ and
$\EV$ (means over representations) for known boundaries, boundaries shifted by
1--3 frames, no boundary knowledge ($L=1$), and a constant hazard. RME alone was
also run with $h=0.10$ and $0.50$.}{tab:reb_boundaries_full}
\rebuttaltable{E52_boundaries_paired.tex}{Block boundaries: paired differences
in recursive $\EH$ with 95\% intervals over representations; $n_+$ is the
number of representations with a positive difference. The last pair of columns
compares RME under each boundary input with RME under known
boundaries.}{tab:reb_boundaries_paired}
\rebuttaltable{E52_access_prior.tex}{Assumed access probability $p$ (true
$p=0.8$), recursive, with known boundaries (a) and with the constant hazard (b):
$\EH$ and $\EV$ of RME and hard validity (means over representations), and the
paired difference in $\EH$ with its 95\% interval; $n_+$ is the number of
representations in which hard validity has higher error.}{tab:reb_prior_full}
\rebuttaltable{E56_correlation.tex}{View correlation, recursive: uniform
$\rho$ sweep, training-estimated $\hat\rho$ (Voronoi only), and independent pixel
noise at levels N1 and N2 with the independent channel. $\EH$ (means over
representations) and paired differences against RME with 95\% intervals; $n_+$
is the number of representations in which the control has higher
error.}{tab:reb_correlation_full}
\rebuttaltable{E54_initialization.tex}{Initialization, restarts every 100
frames: recursive $\EH$ over all frames, including those right after each
restart, for each initialization and decision rule; means over
representations.}{tab:reb_init_full}
\rebuttaltable{E57_single_view.tex}{One view: all update rules, one-step and
recursive; $\EH$, $\EV$, aggregate $R^2$, and the shares of the hidden-frame
loss avoided and of the valid-frame gain retained.}{tab:reb_single_full}
\rebuttaltable{E59_eq4.tex}{Fixed-probe $R^2$ under conditional donors on
CITRIS--Voronoi, per factor, means over five representations: full-observation
$R^2$, the out-of-fold estimate of $R^2_{k\mid-k}$ (negative estimates set to
zero), the observed changed $R^2$, Eq.~\ref{eq:manipulation}, the first-order
value, and the exact split of the observed change into cross-moment and
second-moment terms.}{tab:reb_eq4}
\rebuttaltable{E60_joint_loss.tex}{Joint and sustained loss of access,
recursive, known block length; means over representations. Top: $\EH$ by
coupling $\rho_m$, block length, and donor sharing; the lowest error in each row
is in bold. Bottom: $\rho_m=0.5$, 8-frame blocks, separate donors; mean squared
error over the first two frames after a hidden run ends with all views valid,
and the share of those frames in which a valid view gets marginal validity
below 0.5.}{tab:reb_loss_full}
\rebuttaltable{E55_zero_valid.tex}{Increase in mean squared error from
updating, relative to each rule's own prediction, original masks and known
boundaries; positive values mean that the update hurts. (a) Frames with no valid
view, every assumed $p$ (true $p=0.8$), with paired 95\% intervals; $n_+$ is the
number of representations with a positive increase, and the prior mass on the
all-invalid pattern is in parentheses. (b) All update rules at $p=0.8$, on
factor-frames with zero or one valid view; means over representations, with the
same sign in every representation.}{tab:reb_zero_full}
\rebuttaltable{E55_calibration.tex}{Calibration of RME's maintained belief by
sequence age, recursive, original masks: 95\% coverage, Gaussian negative
log-likelihood (NLL), and dispersion ratio (mean squared error over mean
predicted variance), against the full-observation encoding. Each value is the
median over coordinates within a representation, averaged over
representations.}{tab:reb_calibration}
\rebuttaltable{E61_scm.tex}{Known-coordinate SCM: $\EH$ of every update rule,
one-step and recursive, with the true transition and with a transition fitted
on training episodes; means over five seeds.}{tab:reb_scm_full}
\FloatBarrier
\endgroup

\end{document}